\documentclass[lettersize,journal]{IEEEtran}
\usepackage{amsmath,amsfonts}

\usepackage{array}
\usepackage[caption=false,font=normalsize,labelfont=sf,textfont=sf]{subfig}
\usepackage{textcomp}
\usepackage{stfloats}
\usepackage{url}
\usepackage{verbatim}
\usepackage{graphicx}
\usepackage{cite}
\usepackage{xcolor}
\definecolor{darkred}{RGB}{139,0,0}

\usepackage{upgreek}
\usepackage{bm}
\usepackage{hyperref}
\hypersetup{
    colorlinks=true,
    linkcolor=darkred,
    citecolor=blue,
    urlcolor=blue
}
\usepackage{booktabs}
\usepackage{multirow}
\usepackage{makecell}
\usepackage{adjustbox}
\usepackage{mathrsfs}

\usepackage{amsmath,amssymb}
\usepackage[ruled,vlined,linesnumbered]{algorithm2e}

\DontPrintSemicolon
\SetKwInput{KwIn}{Input}
\SetKwInput{KwOut}{Output}
\SetKwComment{Comment}{$\triangleright$ }{}
\SetAlgoNlRelativeSize{-1}

\begin{document}

\title{DRK-Flow: Physics-Guided Online Multimodal Motion Planning for Rod-Driven Bioprinting Continuum Robots}

\author{Xinyu~Li,~\IEEEmembership{Graduate Student Member,~IEEE,}
        Qian~Tang, Fengyang~Lan,
Hongliang~Ren,~\IEEEmembership{Senior Member,~IEEE,}
Cesare~Stefanini,~\IEEEmembership{Senior Member,~IEEE,}
Jian~S.~Dai,~\IEEEmembership{Fellow,~IEEE,}
        Ying~Zhang, and~Ke~Wu,~\IEEEmembership{Member,~IEEE}%
        
}


\maketitle

\begin{abstract}
Rod-driven bioprinting continuum robots (BCRs) offer a promising approach to minimally invasive repair of knee cartilage defects. During defect-to-defect transitions, moving surgical instruments can disrupt the BCR’s motion, potentially compromising procedural continuity and safety. A multimodal rectified flow planner guided by dual-reduction kinetostatics (DRK-Flow) is proposed for online multimodal motion planning. A dual-reduction kinetostatic (DRK) method provides real-time equilibrium predictions. For geometric reduction, inter-rod constraints yield equivalent Cosserat rods with fewer independent strain fields. For computational reduction, strain-field parameterization and analytical-derivative-based residual-stabilized explicit propagation avoid per-step iterative solves while suppressing numerical drift. Offline, a physics-constrained multimodal expert data generation policy uses DRK predictions to enforce clearance constraints. Weight-diversified optimization yields actions with distinct avoidance preferences from identical BCR and obstacle states. Trained on expert data, a mode-aligned and physics-supervised conditional rectified flow generator produces multimodal candidate actions online without repeated nonlinear optimization. Gaussian latent-space partitioning covers distinct avoidance modes with few candidates, while DRK-based kinetostatic regularization promotes physical consistency. A state-dependent safety layer selects the lowest-cost feasible action using DRK predictions. Simulations and physical experiments showed that although the arthroscope remained stationary during expert data generation, DRK-Flow generalized to dynamic scenarios, adapting the BCR’s trajectory online for collision-free defect-to-defect transitions.
\end{abstract}


\section{INTRODUCTION}
\IEEEPARstart{R}{od-driven} bioprinting continuum robots (BCRs) offer a promising approach for minimally invasive repair of knee cartilage defects owing to their compliant deformation and accessibility in confined spaces \cite{ZJ}. As cartilage defects may occur at multiple sites, BCRs need to perform defect-to-defect motion transitions \cite{Gudas2025}. During these transitions, the BCR must avoid unintended contact with cartilage \cite{Compton2020}. Meanwhile, arthroscope repositioning during surgery \cite{Li2024Arthroscopy} may introduce dynamic intra-articular interference. Existing approaches primarily rely on inverse kinematics at predefined waypoints \cite{13,15,30,179}, making real-time adaptation to interference difficult and thereby compromising procedural continuity and safety. The defect-to-defect transition task can thus be abstracted as an online motion planning problem for rod-driven BCRs in confined environments with uncertain obstacle motion.

For continuum robots (CRs), online motion planning methods include online correction, full replanning, and receding-horizon planning. Online correction adjusts nominal actions to obstacle changes  \cite{161,164,167}, but cannot ensure collision avoidance when the nominal path becomes infeasible. Full replanning searches for new collision-free paths  \cite{162,166}, but incurs high computational costs in dynamic environments. Receding-horizon planning, exemplified by model predictive control (MPC), balances planning foresight and computational efficiency by optimizing finite-horizon actions as the CR moves \cite{183,186}. However, repeated configuration prediction and action optimization at each control cycle remain computationally expensive.

\begin{figure*} [t] %若为figure*则占用双栏，不用则占用单栏。后面的[]是控制参数[h-当前位置，t-顶端，b-底部，p-浮动状态]
	\centering
	\includegraphics[scale=0.5]{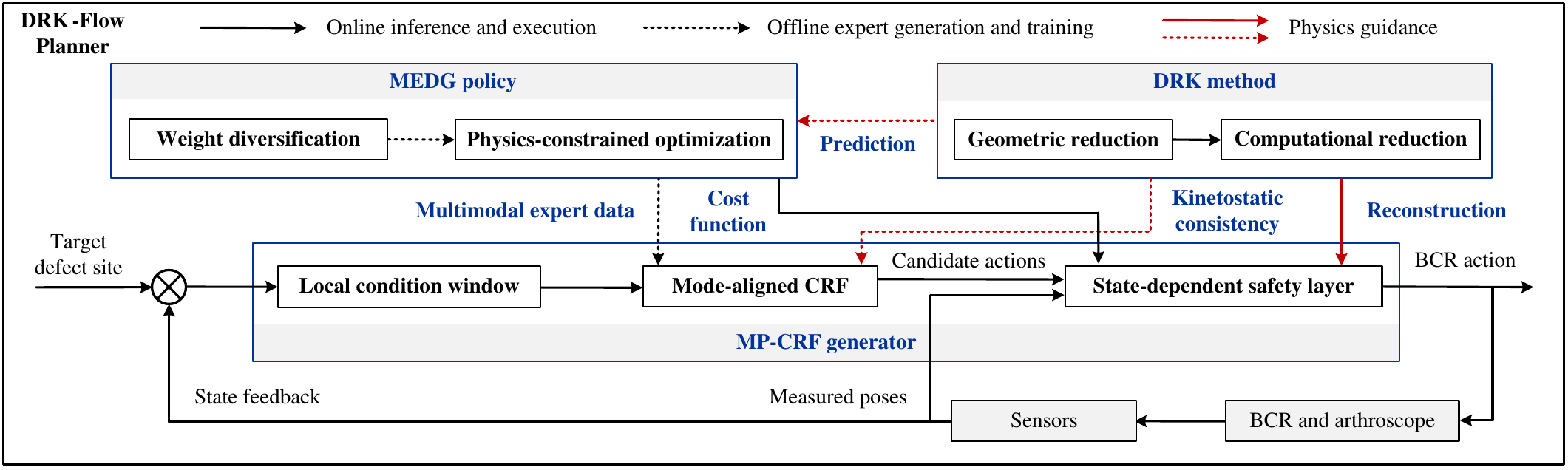} %插入图像，大括号中表示的是：指定文件名。[]中表示图的缩放系数。
	\centering %居中
	\caption{ Architecture of DRK-Flow for online multimodal motion planning of rod-driven BCRs in dynamic and confined environments.}
	\label{Fig_framework} 
\end{figure*}

\IEEEpubidadjcol

In CR modeling, data-driven methods can rapidly predict robot configurations \cite{180,187,195}, but their physical interpretability is limited. Among model-based approaches, although constant-curvature (CC) \cite{204,205} and piecewise constant-curvature (PCC) \cite{206} models simplify configuration calculations by approximating each segment’s centerline as a circular arc, this approximation limits their ability to capture nonlinear deformation within each segment. Cosserat rod theory accounts for material properties and mechanical equilibrium, supporting interpretable configuration prediction but often at higher computational cost \cite{QD,Shi2024Stiffness,196}. To improve efficiency, model simplification and numerical solution strategies have been explored. For model simplification, model dimensionality has been reduced through finite-dimensional strain parameterization and reduced-order representations \cite{188,190,191}. For CRs driven by multiple rods, accounting for the elastic deformation of individual rods and their coupling further increases modeling complexity. Existing studies have explicitly modeled individual rods \cite{ZJ,QD}, or adopted equivalent Cosserat-rod models using equivalent stiffness matrices and actuation mappings \cite{Wang2024Strain,Wang2026TRO}. For multilayer structures, however, these equivalent models still require load mappings that account for rod placement and routing across segments. Combining these mappings with rod-length constraints can complicate model formulation. For numerical solution, closed-form state propagation has been enabled by a local constant-strain Gaussian-process prior \cite{J}, and boundary-value unknowns and MPC decision variables have been jointly optimized \cite{182}. Nevertheless, repeated equilibrium computation during continuous motion can remain computationally expensive.

Regarding online action generation, although heuristic optimization  \cite{185} and learned initializations \cite{201} have been used to accelerate convergence, and shorter prediction horizons \cite{176} and constant control inputs over the prediction horizon \cite{192} have been adopted to reduce optimization complexity, repeated online optimization is still required. To alleviate this burden, guidance learned from offline expert data has been incorporated into receding-horizon planning \cite{202}. In dynamic environments, expert actions generated under a single motion preference may not cover the diverse avoidance maneuvers required to accommodate uncertain obstacle motion, potentially increasing the risk of collision \cite{207}. Even when expert actions are diverse, conventional deterministic regression models typically produce only one prediction for a given input \cite{Florence2022Implicit}, limiting their ability to represent multimodal action distributions. In contrast, multiple candidate actions can be generated under the same planning conditions using generative methods, enhancing decision-making flexibility under dynamic interference   \cite{168,169,170}.  Specifically, in conditional rectified flow (CRF) \cite{203}, generation is guided by task conditions, while approximately straight probability transport paths are learned to reduce the number of numerical integration steps. However, many candidate actions may be required under random sampling to adequately cover different motion preferences, increasing online inference and evaluation costs. Although explicit mode labels enable targeted sampling across motion preferences \cite{OMahoney2025}, appending their encodings to the conditioning vector increases its dimensionality. Moreover, insufficient consideration of physical consistency during training may limit the generalization of generative models to unseen scenarios.

In this paper, a multimodal rectified flow planner guided by dual-reduction kinetostatics (DRK-Flow) is proposed for online multimodal motion planning of rod-driven BCRs in dynamic and confined environments [see Fig.~\ref{Fig_framework}]. The planner samples candidate actions across distinct avoidance modes learned from offline expert actions and uses reduced kinetostatics to guide training and rapidly assess whole-body feasibility, thereby avoiding repeated online action optimization. The main contributions are summarized as follows.

\begin{enumerate}
    \item A dual-reduction kinetostatic (DRK) method is proposed for rod-driven BCRs to enable physics-guided online multimodal motion planning. Real-time equilibrium predictions support physics-constrained expert data generation, physics-supervised CRF training, and physics-based online action evaluation. For geometric reduction, coupled rod deformations are represented by equivalent Cosserat rods using inter-rod constraints, reducing the number of independent strain fields in the Lagrangian kinetostatic model. For computational reduction, strain-field parameterization yields equilibrium equations, from which analytical-derivative-based residual-stabilized explicit propagation (AD-REP) is derived to avoid per-step iterative solves and suppress numerical drift.

    \item A physics-constrained multimodal expert data generation (MEDG) policy is proposed for rod-driven BCRs to accommodate uncertain obstacle motion. Distinct avoidance preferences are derived from the effects of different obstacle motions on feasible BCR maneuvers. When the nominal trajectory is obstructed, weight-diversified optimization is performed from identical BCR and obstacle states using DRK-based equilibrium predictions, yielding physically feasible expert actions with distinct avoidance preferences.

    \item A mode-aligned and physics-supervised conditional rectified flow (MP-CRF) generator is trained on the multimodal expert data generated by MEDG for efficient online generation of multimodal candidate actions without repeated nonlinear optimization. Gaussian latent-space partitioning enables coverage of distinct avoidance modes with few candidates. During training, DRK-based kinetostatic regularization provides physics supervision to promote the physical consistency of generated actions. During online inference, a state-dependent safety layer uses DRK-based equilibrium predictions to evaluate whole-body feasibility and selects the lowest-cost feasible action based on the MEDG cost function.

    \item DRK-Flow is applied to defect-to-defect motion planning for BCRs in minimally invasive knee cartilage repair. Simulations and physical experiments demonstrate that although the arthroscope remains stationary after intrusion during expert data generation, DRK-Flow generalizes to dynamic scenarios involving arthroscope motion, enabling the BCR to adapt its trajectory online and reach the target defect without collision.

\end{enumerate}

The rest of this paper is organized as follows. Section~\ref{section_2} introduces the prototype and problem definition. Section~\ref{section_3} presents the DRK method. Section~\ref{sec:MEDG} details the MEDG policy. Section~\ref{section_4}  describes the MP-CRF generator. Section~\ref{section_5} and Section~\ref{section_6} report simulation and experimental results, respectively. Section~\ref{section_7} concludes this paper.

\begin{figure*} [t] %若为figure*则占用双栏，不用则占用单栏。后面的[]是控制参数[h-当前位置，t-顶端，b-底部，p-浮动状态]
	\centering
	\includegraphics[scale=0.5]{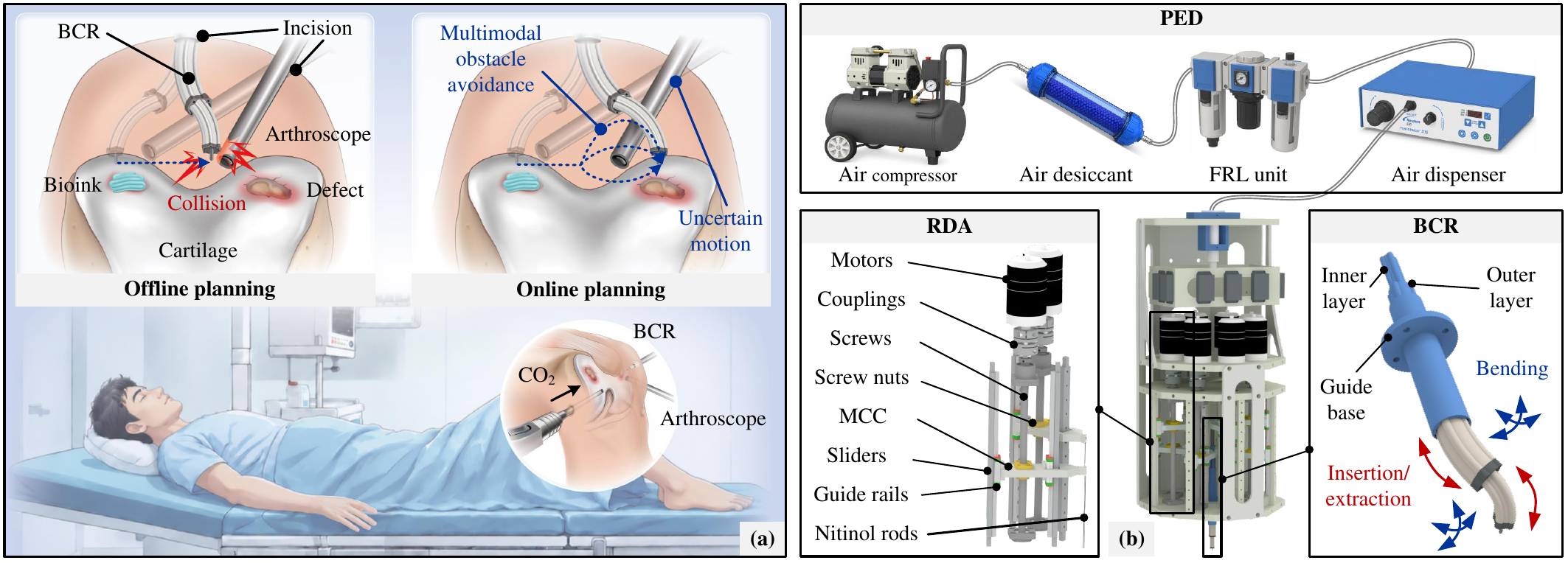} %插入图像，大括号中表示的是：指定文件名。[]中表示图的缩放系数。
	\centering %居中
	\caption{Defect-to-defect transition task and BCRS prototype. (a) Offline and online motion planning for the BCR tip in the presence of dynamic arthroscope interference. (b) Main components of the BCRS prototype (MCC denotes metal connection components, and FRL denotes filter–regulator–lubricator).}
	\label{Fig_structure} 
\end{figure*}

\section{PROBLEM STATEMENT}
\label{section_2}
In this section, the task objective for defect-to-defect transitions is defined, and the rod-driven BCR system is described.

\subsection{Task Objective}
This study focuses on defect-to-defect transitions of the BCR in a knee joint cavity [see Fig.~\ref{Fig_structure}\textcolor{darkred}{(a)}]. Given a target defect location, the BCR tip must move from the current defect to the target while the BCR maintains the prescribed cartilage clearance and avoids collisions with the arthroscope. As the arthroscope moves, the DRK-Flow planner uses the current BCR state and the observed arthroscope pose to update the action sequence online, subject to the BCR actuation limits.

\subsection{Rod-Driven Bioprinting Continuum Robot System}
The previously developed rod-driven bioprinting continuum robot system is adopted as the robotic platform in this study [see Fig.~\ref{Fig_structure}\textcolor{darkred}{(b)}]. The system comprises the BCR, a rod-driven actuator (RDA), and a pneumatic extrusion device (PED) for bioink extrusion. The BCR consists of coaxial inner and outer layers and a guide base, with each layer driven by four rods through the RDA to enable insertion/extraction and bending. Details of the design and validation are provided in \cite{ZJ}.

\section{REAL-TIME DUAL-REDUCTION KINETOSTATIC METHOD FOR ROD-DRIVEN BCRs}
\label{section_3}
In this section, the DRK framework is developed for rod-driven BCRs through geometric reduction and computational reduction. The convergence and numerical stability of the proposed AD-REP are subsequently analyzed.

\subsection{Geometric Reduction for Lagrangian-Based Kinetostatic Modeling}

\begin{figure} [t] %若为figure*则占用双栏，不用则占用单栏。后面的[]是控制参数[h-当前位置，t-顶端，b-底部，p-浮动状态]
	\centering
	\includegraphics[scale=0.5]{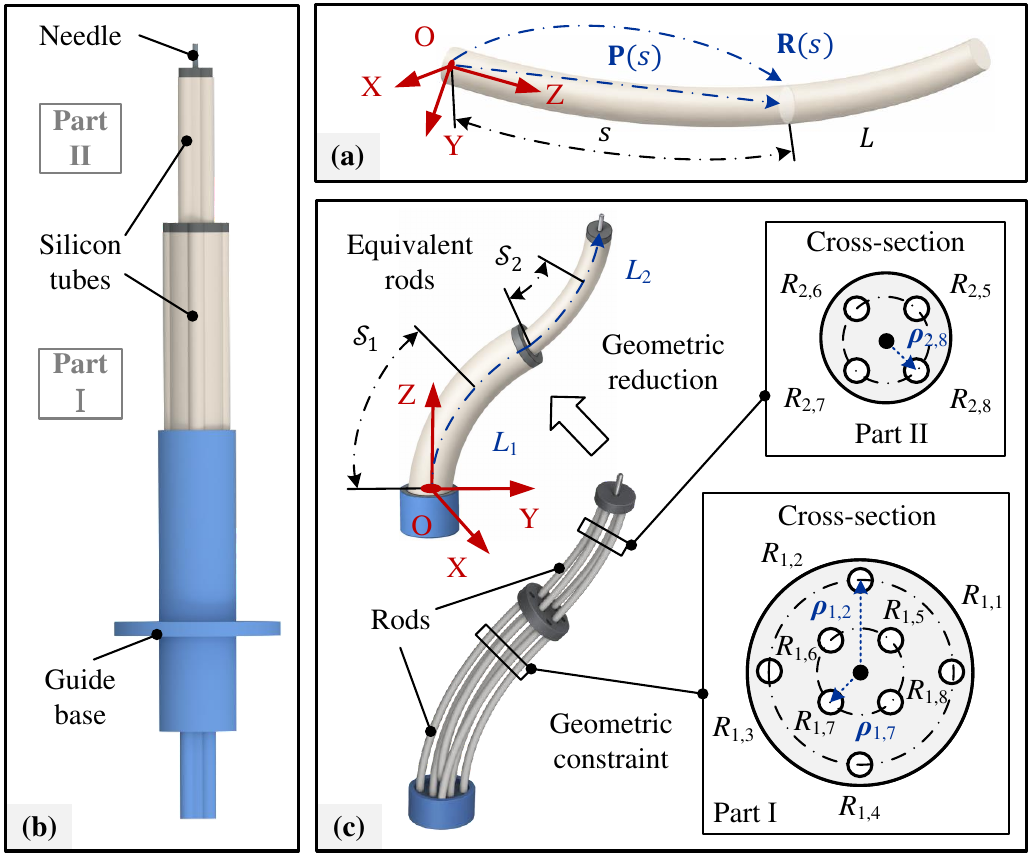} %插入图像，大括号中表示的是：指定文件名。[]中表示图的缩放系数。
	\centering %居中
	\caption{Geometric reduction for Lagrangian-based kinetostatic modeling. (a) Cosserat rod representation. (b) Structure of the BCR. (c) Geometric reduction of the multi-rod structure and cross-sectional geometric constraints.}
	\label{Fig_model} 
\end{figure}

Cosserat-rod theory is employed to describe the continuous deformation of the BCR through its centerline position \(\mathbf P(s)\in\mathbb R^3\) and cross-sectional orientation matrix \(\mathbf R(s)\in SO(3)\), both expressed in the global frame, where \(s\in [0,L]\) denotes the arc-length coordinate [see Fig.~\ref{Fig_model}\textcolor{darkred}{(a)}]. Their spatial evolution is governed by
\begin{equation}
\frac{\mathrm{d}\mathbf{P}(s)}{\mathrm{d}s}
=
\mathbf{R}(s)\bm{\gamma}(s),\frac{\mathrm{d}\mathbf{R}(s)}{\mathrm{d}s}
=
\mathbf{R}(s)
\left[{\bm{\kappa}}(s)\right]^{\wedge},
\label{eq:cosserat_kinematics}
\end{equation}
where $\bm{\gamma}(s)\in\mathbb{R}^3$ and $\bm{\kappa}(s)\in\mathbb{R}^3$ are the shear–extension and curvature–twist strain vectors, respectively, and $(\cdot)^{\wedge}$ denotes the skew-symmetric matrix operator.

To reduce the complexity of modeling multi-rod deformation, the overlapping and protruding regions of the BCR are represented by an equivalent model consisting of two serially connected Cosserat-rod segments, denoted as Parts I and II, respectively [see Fig.~\ref{Fig_model}\textcolor{darkred}{(b)}]. Due to the geometric constraints imposed by the silicone tube, the driving rods are assumed to share a common cross-sectional motion, eliminating the need to model their individual deformations independently. Parts I and II have lengths \(L_1\) and \(L_2\), respectively, and occupy the arc-length intervals \(\mathcal S_1=[0,L_1]\) and \(\mathcal S_2=[L_1,L]\), where \(L=L_1+L_2\).

For rod \(i\in\mathcal I_j\) in Part \(j\), where \(\mathcal I_1={1,\ldots,8}\) and \(\mathcal I_2={5,\ldots,8}\), its fixed cross-sectional offset is denoted by \(\boldsymbol\rho_{j,i}\in\mathbb R^3\)  [see Fig.~\ref{Fig_model}\textcolor{darkred}{(c)}]. Based on (\ref{eq:cosserat_kinematics}) and the shared cross-sectional motion, the corresponding rod length can be directly computed from the strain fields of the equivalent model as
\begin{equation}
\widehat{L}_{j,i}
=
\int_{\mathcal S_j}
\left\|
\boldsymbol{\gamma}(s)
+
\boldsymbol{\kappa}(s)\times\boldsymbol{\rho}_{j,i}
\right\|_2\,\mathrm{d}s.
\label{eq:computed_rod_length}
\end{equation}
where $\widehat{L}_{j,i}$ is the computed
rod length. To ensure consistency between the computed and prescribed rod lengths,
the following geometric constraint is imposed as
\begin{equation}
G_{j, i}=
\widehat{L}_{j,i}-
L_{j,i}
=
0.
\label{eq:rod_length_constraint}
\end{equation}

As only three rod lengths are independently prescribed for each part, 
the independent actuation-length vector is defined as $\mathbf{L}\in\mathbb{R}^6$. The constraints are assembled as
\begin{equation}
\mathbf{G}
\left(\bm{\gamma}(s),
\bm{\kappa}(s),
L_1, L_2, \mathbf{L}
\right)
=
\mathbf{0}.
\label{eq:constraint_vector}
\end{equation}
Once the equilibrium configuration is obtained, the remaining rod lengths
$\mathbf{L}_{\mathrm{rem}}\in\mathbb{R}^{6}$ are evaluated from \eqref{eq:computed_rod_length}.

Based on the reduced geometric model, the equilibrium configuration is determined by minimizing the total potential energy $\Pi$ \cite{Tummers2023Cosserat}, including the elastic strain energy 
and gravitational potential energy, subject to the geometric constraints
\begin{equation}
\begin{aligned}
\min\ &\Pi ={}
\int_0^L \Bigg[
\frac{1}{2}
\left[
(\boldsymbol{\gamma}(s)-\mathbf e_3)^{\mathrm T},
\boldsymbol{\kappa}^{\mathrm T}(s)
\right]
\operatorname{diag}(\mathbf K(s))\\
&\quad\cdot
\left[
(\boldsymbol{\gamma}(s)-\mathbf e_3)^{\mathrm T},
\boldsymbol{\kappa}^{\mathrm T}(s)
\right]^{\mathrm T}
-\mu(s)\mathbf g^{\mathrm T}\mathbf P(s)
\Bigg]\,\mathrm ds,\\
& \mathrm{s.t.}\quad \eqref{eq:constraint_vector}.
\end{aligned}
\label{eq:energy_minimization} 
\end{equation}
where \(\mathbf e_3=[0,0,1]^{\mathrm T}\), \(\mathbf K(s)\in\mathbb R^6\) denotes the piecewise equivalent stiffness vector, \(\mu(s)\) is the mass per unit length, and \(\mathbf g\) is the gravitational acceleration vector.
The stiffness components can be determined following the equivalent stiffness modeling approach in \cite{Wang2024Strain}.

\subsection{Computational Reduction for Stable Numerical Solution}

\subsubsection{Strain-Field Parameterization}
To transform the infinite-dimensional kinetostatic problem into a finite-dimensional form for numerical solution, the strain fields in
\eqref{eq:energy_minimization} are approximated using a finite set of polynomial basis functions \cite{Wu2026ReducedMode}, with the expansion coefficients collected in \(\mathbf a\in\mathbb R^{12n_a}\), where \(n_a\) is the number of expansion coefficients per strain component. Introducing the Lagrange multiplier vector \(\boldsymbol\lambda\in\mathbb R^6\), the first-order Karush–Kuhn–Tucker (KKT) conditions are obtained, with their analytical-gradient form expressed as
\begin{equation}
\begin{aligned}
\mathbf F(\mathbf Y,\mathbf L)
&=
\left[
(\nabla_{\mathbf a}\mathscr {L})^{\mathrm T},
\frac{\partial\mathscr {L}}{\partial L_1},
\frac{\partial\mathscr {L}}{\partial L_2},
\mathbf G^{\mathrm T}
\right]^{\mathrm T}
=\mathbf 0,
\end{aligned}
\label{eq:kkt_residual}
\end{equation}
where $\mathscr L
=\Pi+\boldsymbol\lambda^{\mathrm T}\mathbf G$, $\mathbf Y=[\mathbf {a}^{\mathrm T},L_1,L_2,\boldsymbol{\lambda}^{\mathrm T}]^\mathrm T \in\mathbb R^{12n_a+8}$.
\subsubsection{Analytical-Derivative-Based Residual-Stabilized Explicit Propagation}
Although strain-field parameterization yields a finite-dimensional KKT system, independently solving the equilibrium configuration for each actuation input using an optimization-based method still requires repeated nonlinear optimization \cite{ZJ}. To reduce this computational cost, the AD-REP method is proposed to continuously propagate equilibrium solutions along the actuation trajectory. Starting from a known equilibrium solution \((\mathbf Y_0,\mathbf L_0)\) satisfying \(\mathbf F(\mathbf Y_0,\mathbf L_0)=\mathbf 0\), the time-varying actuation input is represented by \(\mathbf L(t) \in \mathbb R^6\).  Accordingly, the ideal equilibrium trajectory satisfies
\begin{equation}
\mathbf{F}\bigl(\mathbf{Y}(t),\mathbf{L}(t)\bigr)
=
\mathbf{0}.
\label{eq:continuous_equilibrium}
\end{equation}
During numerical propagation, the computed state may deviate from the ideal equilibrium trajectory due to numerical errors. The instantaneous KKT residual vector
$\boldsymbol{\sigma}(t)\in\mathbb{R}^{12n_a+8}$ is therefore defined as
\begin{equation}
\boldsymbol{\sigma}(t)
=
\mathbf{F}\bigl(\mathbf{Y}(t),\mathbf{L}(t)\bigr).
\label{eq:kkt_residual_error}
\end{equation}
Taking the total derivative of $\boldsymbol{\sigma}(t)$ with respect to $t$ gives
\begin{equation}
\dot{\boldsymbol{\sigma}}(t)
=
\mathbf{J}_{\mathrm Y}(t)\dot{\mathbf{Y}}(t)
+
\mathbf{J}_{\mathrm L}(t)\dot{\mathbf{L}}(t),
\label{eq:equilibrium_derivative}
\end{equation}
where
$\mathbf{J}_{\mathrm Y}(t)=
\frac{\partial\mathbf{F}}{\partial\mathbf{Y}(t)}$
and
$\mathbf{J}_{\mathrm L}(t)=
\frac{\partial\mathbf{F}}{\partial\mathbf{L}(t)}$
are the analytical Jacobians of the KKT residual with respect to
$\mathbf{Y}(t)$ and $\mathbf{L}(t)$, respectively. According to \eqref{eq:kkt_residual}, \(\mathbf J_{\mathrm Y}(t)\) is also the Hessian of the Lagrangian \(\mathscr L\) with respect to \(\mathbf Y(t)\) and has the standard KKT block structure. In the conventional explicit Euler (EE) method without residual feedback, assuming $\dot{\boldsymbol{\sigma}}(t)=\mathbf{0}$ leaves truncation errors introduced by the discrete propagation uncorrected, which may lead to accumulated numerical drift. To suppress such drift, an exponentially
stable residual law is imposed as
\begin{equation}
\dot{\boldsymbol{\sigma}}(t)
=
-\eta \boldsymbol{\sigma}(t),
\qquad
\eta>0,
\label{eq:residual_decay}
\end{equation}
where $\eta$ is the residual-correction gain. To mitigate the amplification of numerical perturbations when \(\mathbf J_{\mathrm Y}(t)\) is ill-conditioned, an adaptive damped least-squares method \cite{Chiaverini1994DampedLeastSquares} is adopted. The damped pseudoinverse is defined as
\begin{equation}
   \mathbf J_{\mathrm Y}^{\#}(t)=
\mathbf J_{\mathrm Y}^{\mathrm T}(t)
\left[
\mathbf J_{\mathrm Y}(t)\mathbf J_{\mathrm Y}^{\mathrm T}(t)
+\varpi^2(t)\mathbf I
\right]^{-1}, 
\label{eq:damped_pseudoinverse}
\end{equation}
where the damping factor \(\varpi(t)\) is adaptively adjusted according to the smallest singular value \(\vartheta_{\min}(t)\) of \(\mathbf J_{\mathrm Y}(t)\) as
\begin{equation}
\varpi^2(t)=
\begin{cases}
0,&\vartheta_{\min}(t)\geq\vartheta_{\mathrm{th}},\\[5pt]
\varpi_{\max}^2
\left[
1-\left(\dfrac{\vartheta_{\min}(t)}
{\vartheta_{\mathrm{th}}}\right)^2
\right],
&\vartheta_{\min}(t)<\vartheta_{\mathrm{th}},
\end{cases}
\label{eq:damping_factor}
\end{equation}
where \(\vartheta_{\mathrm{th}}>0\) and \(\varpi_{\max}>0\) denote the prescribed singular-value threshold and maximum damping factor, respectively. As the smallest singular value decreases below the threshold, the damping factor increases, thereby limiting the amplification of numerical perturbations. Applying the \eqref{eq:damped_pseudoinverse} to \eqref{eq:equilibrium_derivative} with the residual law in \eqref{eq:residual_decay} yields the residual-stabilized explicit propagation equation
\begin{equation}
\dot{\mathbf{Y}}(t)
=
-\mathbf{J}_{\mathrm Y}^{\#}(t)
\left[
\mathbf{J}_{\mathrm L}(t)\dot{\mathbf{L}}(t)
+
\eta\boldsymbol{\sigma}(t)
\right].
\label{eq:stabilized_continuous_update}
\end{equation}
Based on the equilibrium state \(\mathbf Y(t)\) propagated by \eqref{eq:stabilized_continuous_update}, the strain fields \(\boldsymbol\gamma(s,t)\) and \(\boldsymbol\kappa(s,t)\) are reconstructed from the coefficient vector \(\mathbf a(t)\). The BCR centerline position \(\mathbf P(s,t)\) and cross-sectional orientation matrix \(\mathbf R(s,t)\) at time $t$ are then obtained by integrating \eqref{eq:cosserat_kinematics} along the arc length. 

\subsection{Convergence and Numerical Stability Analysis}
The KKT residual function \(\mathbf F\) is assumed to be twice continuously differentiable, with a nonsingular Jacobian \(\mathbf J_{\mathrm Y}\) throughout the considered compact operating region \cite{Zaccaria2024Directional}. To analyze the convergence of AD-REP, we substituting \eqref{eq:stabilized_continuous_update} into \eqref{eq:equilibrium_derivative} to obtain the KKT residual dynamics
\begin{equation}
    \begin{aligned}
\dot{\boldsymbol{\sigma}}(t)
={}&-\eta\mathbf J_{\mathrm Y}(t)\mathbf J_{\mathrm Y}^{\#}(t)
\boldsymbol{\sigma}(t)\\
&+\left[\mathbf I-\mathbf J_{\mathrm Y}(t)\mathbf J_{\mathrm Y}^{\#}(t)\right]
\mathbf J_{\mathrm L}(t)\dot{\mathbf {\mathrm L}}(t).
\end{aligned}
\label{eq:KKT_residual_dynamics}
\end{equation}
Consider the Lyapunov function \(V(t)=\boldsymbol{\sigma}^{\mathrm T}(t)\boldsymbol{\sigma}(t)/2\), whose time derivative is \(\dot V(t)=\boldsymbol{\sigma}^{\mathrm T}(t)\dot{\boldsymbol{\sigma}}(t)\). From \eqref{eq:damped_pseudoinverse}, \(\mathbf J_{\mathrm Y}(t)\mathbf J_{\mathrm Y}^{\#}(t)\) is real symmetric, with eigenvalues in the interval \([\vartheta_{\min}^2(t)/(\vartheta_{\min}^2(t)+\varpi^2(t)),1]\). Applying the Rayleigh quotient bounds and the Cauchy–Schwarz inequality gives
\begin{equation}
\begin{aligned}
\dot V(t)\leq{}&
-\frac{\eta\vartheta_{\min}^2(t)}
{\vartheta_{\min}^2(t)+\varpi^2(t)}
\|\boldsymbol{\sigma}(t)\|_2^2\\
&+\frac{\varpi^2(t)}
{\vartheta_{\min}^2(t)+\varpi^2(t)}
\|\boldsymbol{\sigma}(t)\|_2
\|\mathbf J_{\mathrm L}(t)\dot{\mathbf L}(t)\|_2.
\end{aligned}
\end{equation}
When \(\varpi(t)=0\), \(\dot V(t)=-2\eta V(t)\). Thus, in the absence of damping, the KKT residual converges exponentially to zero for \(\eta>0\). When \(\varpi(t)>0\), \(\dot V(t)<0\) whenever
\begin{equation}
\|\boldsymbol{\sigma}(t)\|_2>
\frac{\varpi^2(t)\|\mathbf J_{\mathrm L}(t)\dot{\mathbf L}(t)\|_2}
{\eta\vartheta_{\min}^2(t)}. 
\label{eq:budengshi}
\end{equation}
The continuity and nonsingularity of \(\mathbf J_Y(t)\) ensure that its smallest singular value \(\vartheta_{\min}(t)\) admits a strictly positive lower bound \(\underline{\vartheta}>0\). Moreover, the actuation-rate constraints impose a finite upper bound \(\overline{\nu}>0\) on \(\|\mathbf J_L(t)\dot{\mathbf L}(t)\|_2\). Since \(\varpi(t)\leq\varpi_{\max}\) and \(\boldsymbol{\sigma}(0)=\mathbf 0\), it follows from \eqref{eq:budengshi} that
\begin{equation}
\|\boldsymbol{\sigma}(t)\|_2
\leq
\frac{\varpi_{\max}^{2}\overline{\nu}}
{\eta\underline{\vartheta}^{2}},
\quad \forall t\geq0.
\end{equation}
For any prescribed residual tolerance \(\varepsilon_\sigma>0\), it suffices to select \(\varpi_{\max}\) such that
\begin{equation}
0<\varpi_{\max}<
\underline{\vartheta}
\sqrt{\frac{\eta\varepsilon_\sigma}{\overline{\nu}}},
\end{equation}
Thus, the KKT residual can be maintained within an arbitrarily small neighborhood of the origin by tuning \(\varpi_{\max}\).

To further analyze the numerical stability of AD-REP, \eqref{eq:stabilized_continuous_update} is integrated using the forward Euler method with a time step of \(\Delta t\). A first-order Taylor expansion of the KKT residual followed by substitution of \eqref{eq:KKT_residual_dynamics} yields
\begin{equation}
   \begin{aligned}
\boldsymbol{\sigma}(t+\Delta t)
={}&\left[\mathbf I-\eta\Delta t
\mathbf J_{\mathrm Y}(t)\mathbf J_{\mathrm Y}^{\#}(t)\right]
\boldsymbol{\sigma}(t)\\
&+\Delta t\left[\mathbf I-\mathbf J_{\mathrm Y}(t)
\mathbf J_{\mathrm Y}^{\#}(t)\right]
\mathbf J_{\mathrm L}(t)\dot{\mathbf L}(t)\\
&+\mathcal O(\Delta t^2),
\end{aligned} 
\label{eq:Taylor_expansion}
\end{equation}
where \(\mathcal O(\Delta t^2)\) denotes the higher-order remainder of the Taylor expansion. Based on \eqref{eq:damped_pseudoinverse} and \eqref{eq:damping_factor}, the eigenvalues of the residual propagation matrix \(\mathbf I-\eta\Delta t\mathbf J_{\mathrm Y}(t)\mathbf J_{\mathrm Y}^{\#}(t)\) in \eqref{eq:Taylor_expansion} lie in the interval \([1-\eta\Delta t,1)\). Since this matrix is real symmetric, the residual propagation term is contractive when all its eigenvalues have magnitudes less than unity. Thus, a sufficient condition for stability is
\begin{equation}
   0<\eta\Delta t<2. 
   \label{eq:scl}
\end{equation}
Under this condition, the influence of the current residual on subsequent time steps progressively decays, thereby suppressing the accumulation of numerical errors.

\section{PHYSICS-CONSTRAINED MULTIMODAL EXPERT DATA GENERATION POLICY}
\label{sec:MEDG}
In this section, the MEDG policy is developed for rod-driven BCRs. When an obstacle blocks the nominal trajectory, weight-diversified optimization is performed in the actuation space using DRK-based equilibrium predictions to generate expert actions with distinct avoidance preferences from identical BCR and obstacle states.

\begin{figure} [t] %若为figure*则占用双栏，不用则占用单栏。后面的[]是控制参数[h-当前位置，t-顶端，b-底部，p-浮动状态]
	\centering
	\includegraphics[scale=0.5]{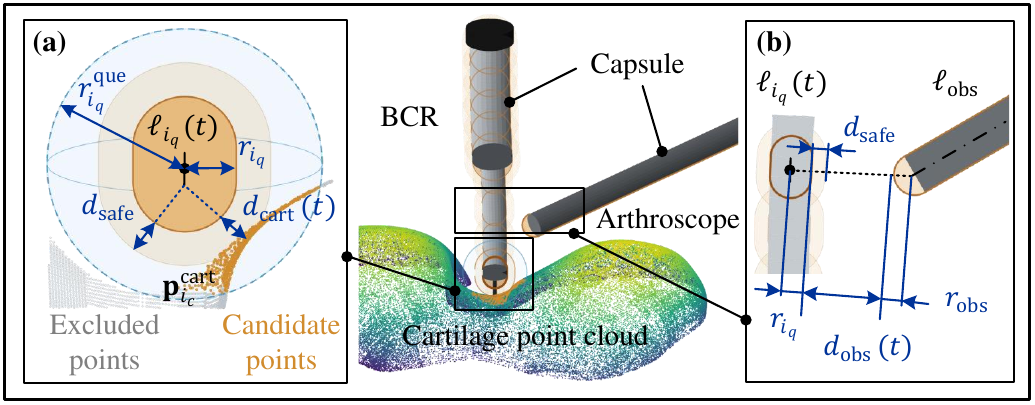} %插入图像，大括号中表示的是：指定文件名。[]中表示图的缩放系数。
	\centering %居中
	\caption{Capsule-based clearance evaluation. (a) KD-tree candidate selection and BCR–cartilage clearance calculation. (b) BCR–arthroscope clearance calculation.}
	\label{Fig_distance} 
\end{figure}

\subsection{Physics-Constrained Optimization in the Actuation Space}
Expert obstacle-avoidance actions are generated directly in the actuation space to avoid configuration discontinuities that may arise when switching between inverse kinematics solutions in workspace planning \cite{184} and to reduce the computational burden associated with strain-space planning \cite{160}. At each update, the rod-length rates \(\dot{\mathbf L}(t)\) are optimized over a finite time horizon \(t\in[0,T]\), where \(t=0\) denotes the current instant and \(T\) is the horizon duration. The candidate action trajectory is defined as \(\mathbf{u}=\{\dot{\mathbf L}(t)\}_{t\in[0,T]}\). The optimal action trajectory \(\mathbf{u}^{*}\) is obtained by solving the following problem
\begin{equation}
\begin{aligned}
\mathbf{u}^{*}
=&
\arg\min_{\mathbf{u}} \, \big[\psi_{\mathrm{ter}}(T)
+
\int_{0}^{T}
\psi_{\mathrm{tra}}(t) \mathrm dt \big]
\\
\mathrm{s.t.}&\quad
\mathbf L(0)=\mathbf L_{\mathrm{cur}}, \,  \mathbf Y(0)=\mathbf Y_{\mathrm{cur}}, \, \eqref{eq:stabilized_continuous_update}, \\ &\dot{\mathbf{L}}_{\min}
\leq
\dot{\mathbf{L}}(t)
\leq
 \dot {\mathbf{ L}}_{\max}, 
\\
&
d_{\mathrm{obs}}(t)
\geq d_{\mathrm{safe}}, \, d_{\mathrm{cart}}(t)
\geq d_{\mathrm{safe}},
\end{aligned}
\label{eq:mpc_prior}
\end{equation}
where \(\psi_{\mathrm{ter}}(T)\) and \(\psi_{\mathrm{tra}}(t)\) are the terminal and running costs, respectively. \(\mathbf L_{\mathrm{cur}}\) and \(\mathbf Y_{\mathrm{cur}}\) are the current actuation-length vector and equilibrium state. The actuation-rate bounds are \(\dot{\mathbf L}_{\min}\) and \(\dot{\mathbf L}_{\max}\). \(d_{\mathrm{obs}}(t)\) and \(d_{\mathrm{cart}}(t)\) denote the minimum clearances from the BCR to the arthroscope and cartilage, respectively, with \(d_{\mathrm{safe}}\) specifying the required minimum. The initial rod-length rate vector of the optimal action trajectory is used as the expert action at the current update.

A 3D point cloud of the cartilage surface, including the defect regions, is reconstructed from multi-view arthroscopic images using photogrammetry \cite{Bertelsen2024}. The defect regions are delineated on the reconstructed surface to identify the target locations. The cartilage points, denoted by \(\mathbf{p}_{i_c}^{\mathrm{cart}}\), are used to evaluate the minimum BCR–cartilage clearance \(d_{\mathrm{cart}}(t)\).

\begin{figure*} [t] %若为figure*则占用双栏，不用则占用单栏。后面的[]是控制参数[h-当前位置，t-顶端，b-底部，p-浮动状态]
	\centering
	\includegraphics[scale=0.5]{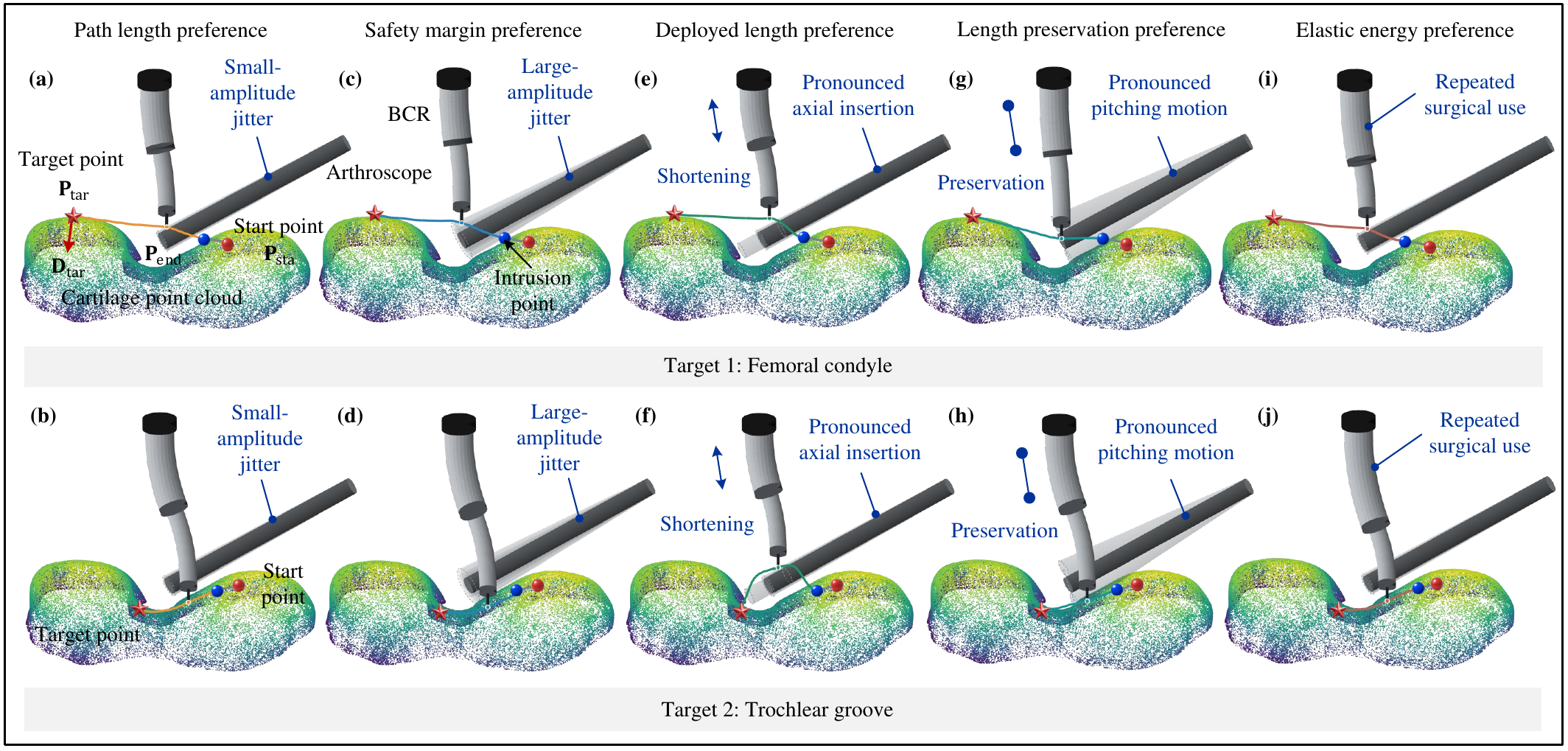} %插入图像，大括号中表示的是：指定文件名。[]中表示图的缩放系数。
	\centering %居中
	\caption{Multimodal obstacle-avoidance preferences for two representative scenarios: transitions to defects on the femoral condyle (top row) and in the trochlear groove (bottom row). (a), (b) Path length preference. (c), (d) Safety margin preference. (e), (f) Deployed length preference (shortening). (g), (h) Deployed length preference (preservation). (i), (j) Elastic energy preference.}
	\label{Fig_MPC_action} 
\end{figure*}

To simplify clearance calculations, the BCR at each predicted configuration is approximated by \(n_q\) capsules. The axis segment and radius of the \(i_q\)-th capsule are denoted by \(\ell_{i_q}(t)\) and \(r_{i_q}\), respectively. The arthroscope is represented by a capsule with axis segment \(\ell_{\mathrm{obs}}(t)\) and radius \(r_{\mathrm{obs}}\). The minimum BCR–arthroscope clearance \(d_{\mathrm{obs}}(t)\) and the minimum BCR–cartilage clearance \(d_{\mathrm{cart}}(t)\) [see Fig.~\ref{Fig_distance}\textcolor{darkred}{(a)} and \textcolor{darkred}{(b)}] are given by
\begin{equation}
\label{eq:capsule_clearances}
\begin{aligned}
d_{\mathrm{obs}}(t)
&=
\min_{i_q}
\left[
\operatorname{dist}\!\left(
\ell_{i_q}(t),\ell_{\mathrm{obs}}(t)
\right)-r_{i_q}-r_{\mathrm{obs}}
\right],
\\[4pt]
d_{\mathrm{cart}}(t)
&=
\min_{i_q,i_c}
\left[
\operatorname{dist}\!\left(
\mathbf p_{i_c}^{\mathrm{cart}},\ell_{i_q}(t)
\right)-r_{i_q}
\right],
\end{aligned}
\end{equation}
where \(\operatorname{dist}(\cdot,\cdot)\) denotes the minimum Euclidean distance between a point and a finite line segment or between two finite line segments. Negative clearance indicates geometric overlap. At initialization, a \(k\)-dimensional tree (KD-tree)~\cite{Bentley1975Multidimensional} is constructed from the cartilage point cloud. For each capsule, the KD-tree retrieves cartilage points within its minimum bounding sphere expanded radially by \(d_{\mathrm{ref}}\).

\subsection{Weight-Diversified Multimodal Expert Data Generation}
During arthroscopy, the scope may be advanced or retracted along its axis or pivoted about the entry portal to adjust the viewing direction \cite{shu2025arthroscopy}, and manual handling may introduce jitter \cite{hua2025arthroscopy}. Because these motions can change which routes remain available to the BCR during defect-to-defect transitions, different sets of running-cost weights are used to generate expert actions with distinct avoidance preferences.

A nominal trajectory toward the target defect is generated using the common weight vector \(\boldsymbol{\omega}^{\mathrm{com}}\in\mathbb{R}^8\). During expert data generation, the arthroscope abruptly intrudes into the BCR’s nominal path at a sampled pose and remains stationary throughout the subsequent avoidance maneuver. The BCR state and arthroscope pose at the onset of intrusion serve as common initial conditions for solving the optimization problem in \eqref{eq:mpc_prior}  separately for each of the \(n_m\) weight vectors \(\boldsymbol{\omega}^{(i_m)}\in\mathbb{R}^{8}\). Distinct avoidance preferences are encoded by varying the relative weights of the running-cost terms, while the terminal cost is shared across modes. For \(i_m=1,\ldots,n_m\), these costs are given by
\begin{equation}
\label{eq:multimodal_costs}
\begin{aligned}
\psi_{\mathrm{tra}}^{(i_m)}(t)
&=
\left(\boldsymbol{\omega}^{(i_m)}\right)^{\mathrm T}
\boldsymbol{\phi}_{\mathrm{tra}}(t),
\\[4pt]
\psi_{\mathrm{ter}}(T)
&={}
\omega_{\mathrm{pos}}^{\mathrm{ter}}\phi_{\mathrm{pos}}(T)
+
\omega_{\mathrm{ori}}^{\mathrm{ter}}\phi_{\mathrm{ori}}(T),
\end{aligned}
\end{equation}
where $\omega_{\mathrm{pos}}^{\mathrm{ter}}$ and $\omega_{\mathrm{ori}}^{\mathrm{ter}}$ penalize position and orientation errors at the end of the prediction horizon, respectively, and 
$\boldsymbol{\omega}^{(i_m)}=[
\omega_{\mathrm{len}}^{(i_m)},
\omega_{\mathrm{safe}}^{(i_m)},
\omega_{\mathrm{ext}}^{(i_m)},
\omega_{\mathrm{hold}}^{(i_m)},
\omega_{\mathrm{ene}}^{(i_m)},
\omega_{\mathrm{sm}}^{(i_m)},
\omega_{\mathrm{pos}}^{(i_m)}, 
\omega_{\mathrm{ori}}^{(i_m)}]^{\mathrm T}$
is the running-cost weight vector for the $i_m$-th mode. The individual components of the corresponding cost vector
$\boldsymbol{\phi}_{\mathrm{tra}}(t)=[
\phi_{\mathrm{len}}(t),
\phi_{\mathrm{safe}}(t),
\phi_{\mathrm{ext}}(t),
\phi_{\mathrm{hold}}(t),
\phi_{\mathrm{ene}}(t),
\phi_{\mathrm{sm}}(t),
\phi_{\mathrm{pos}}(t),\allowbreak
\phi_{\mathrm{ori}}(t)]^{\mathrm T}$
are defined as follows.

(1) \textit{Path length cost}: To reduce unnecessary detours and improve transition efficiency under small-amplitude jitter [see Fig.~\ref{Fig_MPC_action}\textcolor{darkred}{(a)} and \textcolor{darkred}{(b)}], a normalized BCR tip path length cost is defined as
\begin{equation}
\label{eq:path_length_cost}
\phi_{\mathrm{len}}(t)
=
\frac{1}{L_{\max}}
\left\|
\frac{\mathrm d\mathbf P(L(t),t)}{\mathrm dt}
\right\|_{2},
\end{equation}
where $L_{\max}$ is the maximum value of the BCR length $L$.

(2) \textit{Safety margin cost}: To reduce collision risk caused by large-amplitude jitter [see Fig.~\ref{Fig_MPC_action}\textcolor{darkred}{(c)} and \textcolor{darkred}{(d)}], a safety margin cost is introduced to penalize clearance below a prescribed threshold. This cost is defined as
\begin{equation}
\label{eq:safety_margin_cost}
\phi_{\mathrm{safe}}(t)
=
\frac{1}{T}
\left[
\max\left(
0,\,
\frac{d_{\mathrm{ref}}-d_{\min}(t)}
{d_{\mathrm{ref}}}
\right)
\right]^2,
\end{equation}
where \(d_{\min}(t)=\min\{d_{\mathrm{obs}}(t),d_{\mathrm{cart}}(t)\}\) denotes the minimum clearance computed using the capsule representation in \eqref{eq:capsule_clearances} at prediction time \(t\). Here, \(d_{\mathrm{ref}}>d_{\mathrm{safe}}\) denotes the desired clearance, and the penalty vanishes when \(d_{\min}(t)\geq d_{\mathrm{ref}}\).

(3) \textit{Deployed length cost}: To reduce collision risk from axial insertion of the arthroscope [see Fig.~\ref{Fig_MPC_action}\textcolor{darkred}{(e)} and \textcolor{darkred}{(f)}], a deployed length cost is introduced to encourage BCR retraction during defect-to-defect transitions and reduce its spatial occupancy within the joint cavity. This cost is defined as
\begin{equation}
\label{eq:deployed_length_cost}
\phi_{\mathrm{ext}}(t)
=
\frac{L(t)}{T L_{\max}},
\end{equation}

(4) \textit{Length preservation cost:}
During arthroscope pitching, shortening the BCR to pass above the arthroscope may increase the risk of collision. The length preservation cost therefore penalizes deviations from the segment lengths at the onset of avoidance, favoring lateral bending [see Fig.~\ref{Fig_MPC_action}\textcolor{darkred}{(g)} and \textcolor{darkred}{(h)}]. This cost is defined as
\begin{equation}
\phi_{\mathrm{hold}}(t)
=
\frac{1}{T}
\left[
\left(
\frac{L_1(t)-L_{1,\mathrm{obs}}}{L_{\max}}
\right)^2
+
\left(
\frac{L_2(t)-L_{2,\mathrm{obs}}}{L_{\max}}
\right)^2
\right],
\label{eq:length_preservation_cost}
\end{equation}
where $L_1(t)$ and $L_2(t)$ denote the lengths of Parts~I and~II, respectively. The reference lengths $L_{1,\mathrm{obs}}$ and $L_{2,\mathrm{obs}}$ are their respective values when obstacle avoidance is triggered and remain fixed throughout the avoidance maneuver.

(5) \textit{Elastic energy cost:}
Given that the BCR is intended for repeated surgical use, this cost favors configurations with lower elastic strain energy during defect-to-defect transitions [see Fig.~\ref{Fig_MPC_action}\textcolor{darkred}{(i)} and \textcolor{darkred}{(j)}]. This cost is defined as
\begin{equation}
\phi_{\mathrm{ene}}(t)
=
\frac{E_{\mathrm{el}}(t)}{T E_{\mathrm{ref}}},
\label{eq:elastic_energy_cost}
\end{equation}
where $E_{\mathrm{el}}(t)$ denotes the total elastic strain energy of the BCR, computed from the elastic energy term in \eqref{eq:energy_minimization}, and $E_{\mathrm{ref}}>0$ is a reference energy for normalization.

(6) \textit{Actuation smoothness cost}: To suppress abrupt changes in actuation rates and promote smooth BCR motion, an actuation smoothness cost is defined as a normalized quadratic penalty on the second time derivative of the rod-length vector
\begin{equation}
\label{eq:actuation_smoothness_cost}
\phi_{\mathrm{sm}}(t)
=
\left\|
\frac{\ddot{\mathbf L}(t)}{a_{\mathrm{ref}}}
\right\|_2^2,
\end{equation}
where \(\ddot{\mathbf L}(t)\) denotes the second time derivative of the actuation-length vector, representing the rate of change of actuation velocity, and \(a_{\mathrm{ref}}\) is the corresponding normalization scale.

(7) \textit{Target position cost}: To guide the BCR tip toward the target position, a normalized squared position error is defined as
\begin{equation}
\label{eq:target_position_cost}
\phi_{\mathrm{pos}}(t)
=
\left\|
\frac{\mathbf P(L(t),t)-\mathbf P_{\mathrm{tar}}}
{L_{\max}}
\right\|_2^2,
\end{equation}
where $\mathbf P_{\mathrm{tar}}$ denotes the target BCR tip position.

(8) \textit{Target orientation cost}: To align the BCR tip axis with the target direction, the orientation cost is defined as the squared normalized angle between their unit vectors
\begin{equation}
\label{eq:target_orientation_cost}
\phi_{\mathrm{ori}}(t)
=
\frac{1}{\pi^{2}}
\arccos^{2}\!\left(
[\mathbf R(L(t),t)\mathbf e_3]^{\mathrm T}
\mathbf D_{\mathrm{tar}}
\right),
\end{equation}
where \(\mathbf R(L(t),t)\mathbf e_3\) and \(\mathbf D_{\mathrm{tar}}\) denote the BCR tip and target unit directions, respectively.

\begin{algorithm}[!t]
\caption{Multimodal Expert Data Generation for
Intra-Articular Defect-to-Defect Transitions}
\label{alg:multimodal_expert_generation}
\small

\KwIn{Initial equilibrium $(\mathbf L_0,\mathbf Y_0)$;
target position $\mathbf P_{\mathrm{tar}}$
and unit direction $\mathbf D_{\mathrm{tar}}$;
cartilage point cloud and sampled intrusion scenarios;
common weights $\boldsymbol{\omega}^{\mathrm{com}}$;
mode weights
$\{\boldsymbol{\omega}^{(i_m)}\}_{i_m=1}^{n_m}$;
terminal weights
$\omega_{\mathrm{pos}}^{\mathrm{ter}},
 \omega_{\mathrm{ori}}^{\mathrm{ter}}$;
prediction horizon $T$;
rate bounds $\dot{\mathbf L}_{\min},\dot{\mathbf L}_{\max}$;
clearance threshold $d_{\mathrm{safe}}$.}

$\mathcal D\gets\varnothing$\;

Build a KD-tree from the cartilage point cloud for the cartilage clearance checks in \eqref{eq:capsule_clearances}\;

\ForEach{sampled intrusion scenario}{

    $(\mathbf L_{\mathrm{cur}},\mathbf Y_{\mathrm{cur}})
    \gets(\mathbf L_0,\mathbf Y_0)$;
    initialize the scenario\;

    Set $\mathbf P_{\mathrm{sta}}$
    to the initial BCR tip position\;

    Run \eqref{eq:mpc_prior} with
    $\boldsymbol{\omega}^{\mathrm{com}}$
    until the target is reached, the nominal prediction
    is obstructed, or continuation is infeasible
    \Comment*[r]{AD-REP \eqref{eq:stabilized_continuous_update}}

    \If{no obstruction is triggered}{
        \lIf{the target is reached}{
            Store the trajectory in $\mathcal D$
        }
        \textbf{continue}\;
    }

    Save the trigger state, reference lengths
    $L_{1,\mathrm{obs}},L_{2,\mathrm{obs}}$,
    actuation history, trajectory prefix,
    and obstacle-scenario state\;

    \For{$i_m=1,\ldots,n_m$}{

        Restore the saved state, history, and prefix;
        replay the same obstacle evolution\;

        Activate $\boldsymbol{\omega}^{(i_m)}$\;

        \While{the target is not reached}{

            Reset the local prediction time: $t\gets0$\;

            \If{the recovery condition in \eqref{swtich} is satisfied}{

                Restore the common weights
                $\boldsymbol{\omega}^{\mathrm{com}}$\;

            }

            Solve \eqref{eq:mpc_prior} with the active weights
            to obtain $\mathbf u^*$
            \Comment*[r]{AD-REP \eqref{eq:stabilized_continuous_update}}

            \lIf{no feasible solution is obtained}{
                \textbf{break}
            }

            Apply the initial segment of $\mathbf u^*$;
            record the state--action pair\;

            Update
            $(\mathbf L_{\mathrm{cur}},\mathbf Y_{\mathrm{cur}})$
            and the obstacle state\;
        }

        \lIf{the target is reached}{
            Store the trajectory and $i_m$ in $\mathcal D$
        }
    }
}

\KwOut{Expert state--action dataset $\mathcal D$.}

\end{algorithm}

The common weight vector \(\boldsymbol{\omega}^{\mathrm{com}}\) is restored when 
\begin{equation}
  \frac{
    \big[\mathbf{P}(L(0),0)-\mathbf{P}_{\mathrm{end}}(0)\big]^{\mathrm T}
    \big(\mathbf{P}_{\mathrm{tar}}-\mathbf{P}_{\mathrm{sta}}\big)
  }{
    \big\lVert\mathbf{P}_{\mathrm{tar}}-\mathbf{P}_{\mathrm{sta}}\big\rVert
  }
  \geq d_{\mathrm{safe}},
  \label{swtich}
\end{equation}
where \(\mathbf P_{\mathrm{sta}}\) and \(\mathbf P_{\mathrm{tar}}\) denote the initial and target BCR tip positions for the defect-to-defect transition in the global frame, respectively, and \(\mathbf P_{\mathrm{end}}(0)\) denotes the current global position of the obstacle’s distal end. The generated expert state--action trajectories form the dataset
\begin{equation}
    \mathcal{D}
    = \left\{\mathcal{T}_{i_{\mathcal{D}}}\right\}_{i_{\mathcal{D}}=1}^{n_{\mathcal{D}}},
    \label{eq:expert_dataset}
\end{equation}
where $\mathcal{T}_{i_{\mathcal{D}}}$ denotes the $i_{\mathcal{D}}$-th expert
state--action trajectory and $n_{\mathcal{D}}$ is the total number of trajectories. The complete expert action generation procedure is summarized in Algorithm~\ref{alg:multimodal_expert_generation}.

\section{EFFICIENT CONDITIONAL RECTIFIED FLOW GENERATOR FOR MULTIMODAL EXPERT POLICY LEARNING}
\label{section_4}
In this section, MP-CRF is trained on multimodal expert data generated by MEDG using mode alignment to capture distinct avoidance preferences and DRK-based kinetostatic regularization to promote the physical consistency of generated action trajectories. During online receding-horizon inference, MP-CRF generates multimodal candidate action trajectories without repeated nonlinear optimization. The state-dependent safety layer then uses DRK predictions to evaluate whole-body feasibility and selects the lowest-cost feasible trajectory based on the MEDG cost function.

\begin{figure*} [t] %若为figure*则占用双栏，不用则占用单栏。后面的[]是控制参数[h-当前位置，t-顶端，b-底部，p-浮动状态]
	\centering
	\includegraphics[scale=0.5]{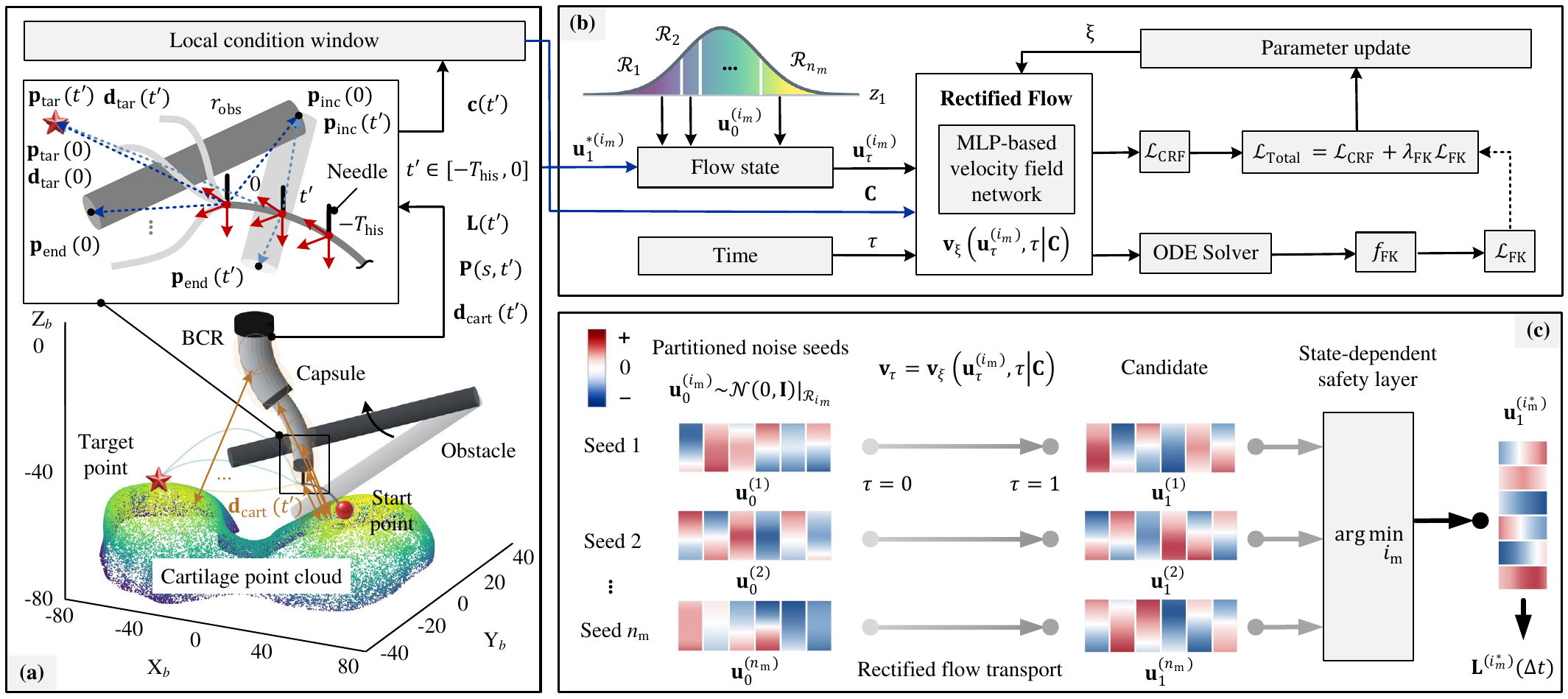} %插入图像，大括号中表示的是：指定文件名。[]中表示图的缩放系数。
	\centering %居中
	\caption{Conditional rectified flow generator. (a) Local condition window encoding. (b) Conditional rectified flow training. (c) Online receding-horizon generation}
	\label{Fig_flow} 
\end{figure*}

\subsection{Mode-Aligned and Physics-Informed Training}
\subsubsection{Local Condition Window Encoding}
The DRK-Flow planner uses MP-CRF to generate candidate actuation-rate trajectories. During training, a local condition window is constructed from the expert dataset \(\mathcal D\) to capture recent motion and promote temporal consistency in action generation [see Fig.~\ref{Fig_flow}\textcolor{darkred}{(a)}]. With the current instant set to \(t=0\) at each update, this window is defined as
\begin{equation}
\mathbf C
=
\left\{
\mathbf c(t')
\right\}_{t'\in[-T_{\mathrm{his}},\,0]},
\label{eq:local_condition_window}
\end{equation}
where \(T_{\mathrm{his}}\) denotes the history window duration. The condition vector at time \(t'\) is defined as
\begin{equation}
\begin{aligned}
\mathbf{c}(t')=&\Bigl[
\mathbf{p}_{\mathrm{end}}^{\mathrm T}(t'),
\mathbf{p}_{\mathrm{inc}}^{\mathrm T}(t'),
\mathbf{p}_{\mathrm{tar}}^{\mathrm T}(t'),\mathbf{d}_{\mathrm{tar}}^{\mathrm T}(t'), 
\mathbf{L}^{\mathrm T}(t'),\\
&\mathbf{P}^{\mathrm T}(s,t'), \mathbf{d}^{\mathrm T}_{\mathrm{cart}}(t')
\Bigr]^{\mathrm T}.
\end{aligned}
\label{eq:local_condition}
\end{equation}
Here, \(\mathbf p_{\mathrm{end}}(t')\), \(\mathbf p_{\mathrm{inc}}(t')\), and \(\mathbf p_{\mathrm{tar}}(t')\) denote the relative positions of the obstacle endpoint, incision point, and target, respectively, while \(\mathbf d_{\mathrm{tar}}(t')\) denotes the target direction. These quantities are expressed in the local BCR tip frame, whose origin position and orientation relative to the global frame are given by \(\mathbf P(L(t'),t')\) and \(\mathbf R(L(t'),t')\), reconstructed using \eqref{eq:cosserat_kinematics}. The vector \(\mathbf d_{\mathrm{cart}}(t')\) collects the minimum clearances between each of the \(n_q\) BCR capsules and the cartilage point cloud, arranged in capsule-index order.

\subsubsection{Mode Alignment via Gaussian Latent-Space Partitioning}
Conditioned on the local window \(\mathbf C\), the CRF is trained using the expert dataset \(\mathcal D\) to learn the multimodal distribution of expert action trajectories generated by the MEDG policy. For the \(i_m\)-th weight vector, the expert action is given by
\begin{equation}
\mathbf u_1^{*(i_m)}
=\left\{\dot{\mathbf L}^{*(i_m)}(t)\right\}_{t\in[0,T]},
\label{eq:expert_action_segment}
\end{equation}
where \(\dot{\mathbf L}^{*(i_m)}(t)\) denotes the optimal rod-length rate vector obtained by solving \eqref{eq:mpc_prior} with the weight vector \(\boldsymbol{\omega}^{(i_m)}\).

To avoid the increase in conditioning input dimensionality introduced by explicit mode labels \cite{OMahoney2025}, each expert preference is assigned a distinct region of the Gaussian latent space. Each dimension of the six-dimensional standard Gaussian latent space is partitioned into \(n_m\) nonoverlapping intervals of equal probability mass [see Fig.~\ref{Fig_flow}\textcolor{darkred}{(b)}]. The latent region corresponding to the \(i_m\)-th expert preference is defined as
\begin{equation}
\mathcal R_{i_m}
=
\left\{
\mathbf z\in\mathbb R^6:
\Phi^{-1}\!\left(\frac{i_m-1}{n_m}\right)
\le z_{i_l} <
\Phi^{-1}\!\left(\frac{i_m}{n_m}\right)
\right\},
\label{eq:gaussian_latent_partition}
\end{equation}
where \(z_{i_l}\) denotes the \(i_l\)-th component of the latent vector \(\mathbf z\), with \(i_l\in\{1,\ldots,6\}\), and $\Phi^{-1}$ is the inverse cumulative distribution function of the standard normal distribution, with $\Phi^{-1}(0)=-\infty$ and $\Phi^{-1}(1)=+\infty$. Each region \(\mathcal R_{i_m}\) corresponds to an MPC weight vector \(\boldsymbol{\omega}^{(i_m)}\).

During training, an initial state is sampled from each region as \(\mathbf u_{0}^{(i_m)}
\sim
\left.\mathcal N(\mathbf0,\mathbf I)\right|_{\mathcal R_{i_m}}\). A linear probability path is constructed between each initial state and its corresponding expert target \(\mathbf u_{\tau}^{(i_m)}=(1-\tau)\mathbf u_{0}^{(i_m)}+\tau\mathbf u_{1}^{*(i_m)}\), where \(\tau\in[0,1]\) denotes the normalized flow time. The target velocity along this path is therefore \(\mathbf v_{\tau}^{*(i_m)}=\mathbf u_{1}^{*(i_m)}-\mathbf u_{0}^{(i_m)}\). During generation, the evolution of the flow state with respect to \(\tau\) is governed by the ordinary differential equation (ODE)
\begin{equation}
\mathbf{v}_{\tau}^{(i_m)}=\frac{\mathrm{d}\mathbf{u}_{\tau}^{(i_m)}}{\mathrm{d}\tau}
=
\mathbf{v}_{\xi}
\left(
\mathbf{u}_{\tau}^{(i_m)},
\tau
\mid
\mathbf{C}
\right),
\label{eq:ode}
\end{equation}
where $\mathbf{v}_{\xi}(\cdot)$ denotes the conditional velocity field parameterized by $\xi$. A four-layer multilayer perceptron (MLP), with 1024 hidden units in each layer, is employed to parameterize the velocity field. The flow-matching objective is defined as
\begin{equation}
\mathcal{L}_{\mathrm{CRF}}
=
\mathbb{E}
\left[
\left\|
\mathbf{v}_{\xi}
(\mathbf{u}_{\tau}^{(i_m)},\tau\mid\mathbf{C})
-
\mathbf{v}_{\tau}^{*(i_m)}
\right\|_{2}^{2}
\right].
\label{eq:crf_loss}
\end{equation}

\subsubsection{Physics-Informed Consistency Regularization}
To suppress tip pose errors induced by the nonlinear
mapping of actuation prediction errors into task space, a kinetostatic
consistency loss based on \eqref{eq:stabilized_continuous_update} is defined over
the continuous prediction horizon $t\in[0,T]$ as
\begin{equation}
\begin{aligned}
\mathcal{L}_{\mathrm{FK}}
=&
\frac{1}{T}\int_0^T
\Bigl[
\left\|
\widehat{\mathbf{P}}\bigl(\widehat{L}(t),t\bigr)
-
\mathbf{P}\bigl(L(t),t\bigr)
\right\|_2^2
\\
&+
\lambda_{\mathrm{ori}}
\left\|
\left[
\widehat{\mathbf{R}}\bigl(\widehat{L}(t),t\bigr)
-
\mathbf{R}\bigl(L(t),t\bigr)
\right]\mathbf{e}_3
\right\|_2^2
\Bigr]\,\mathrm{d}t ,
\end{aligned}
\label{eq:kinetostatic_consistency}
\end{equation}
where $\widehat{\mathbf{P}}(s,t)$ and
$\widehat{\mathbf{R}}(s,t)$ denote the centerline position and
cross-sectional rotation matrix reconstructed from the generated
actuation trajectory at flow time $\tau=1$, respectively.
The quantities $\mathbf{P}(s,t)$ and $\mathbf{R}(s,t)$ denote the
corresponding results for the paired expert actuation trajectory.
All quantities are expressed in the global frame.
The lengths $\widehat{L}(t)$ and $L(t)$ are the total BCR lengths
associated with the generated and expert trajectories, respectively.
The vector $\mathbf{e}_3=[0,0,1]^{\mathrm{T}}$ is the third local basis
vector, and multiplication by the rotation matrix gives the axial
unit direction in the global frame.
The coefficient $\lambda_{\mathrm{ori}}$ weights the direction error. The total training loss is defined as
\begin{equation}
\mathcal{L}_{\mathrm{total}}
=
\mathcal{L}_{\mathrm{CRF}}
+
\lambda_{\mathrm{FK}}\mathcal{L}_{\mathrm{FK}},
\label{eq:total_training_loss}
\end{equation}
where $\lambda_{\mathrm{FK}}$ weights the kinetostatic consistency loss.

\subsection{State-Dependent Online Receding-Horizon Inference}
\subsubsection{Multimodal Action Inference}
Given the local condition window \(\mathbf C\), MP-CRF independently samples \(n_m\) initial states \(\mathbf u_0^{(i_m)}\sim\left.\mathcal N(\mathbf 0,\mathbf I)\right|_{\mathcal R_{i_m}}\) and propagates each from \(\tau=0\) to \(\tau=1\) by integrating \eqref{eq:ode}, yielding the candidate action trajectories \({\mathbf u_1^{(i_m)}}\). The BCR configuration along each candidate action trajectory is reconstructed using the AD-REP method in \eqref{eq:stabilized_continuous_update}.

\subsubsection{State-Dependent Safety Layer}
The safety layer uses the MEDG cost function in \eqref{eq:mpc_prior} to rank the feasible candidate action trajectories. The weights of the running cost in \eqref{eq:multimodal_costs} are selected according to the observed arthroscope motion. In the absence of an intrusion, the safety layer uses the common weight vector \(\boldsymbol{\omega}^{\mathrm{com}}\). When the arthroscope intrudes into the BCR’s planned path, the safety layer enters avoidance mode. At each planning update in this mode, the safety layer evaluates the arthroscope motion using the tip positions \(\mathbf P_{\mathrm{end}}(t')\) observed over \(t'\in[-T_{\mathrm{his}},0]\). Let \(\mathbf P_{\mathrm{inc}}\) denote the fixed entry point in the global frame. The insertion depth is then \(\ell(t')=\|\mathbf P_{\mathrm{end}}(t')-\mathbf P_{\mathrm{inc}}\|_2\). Over this window, the maximum tip displacement \(D_{\mathrm{obs}}\) and the net change in insertion depth \(\Delta\ell\) are given by
\begin{equation}
   \begin{aligned}
D_{\mathrm{obs}}
&=\max_{t'_1,t'_2}
\left\|\mathbf P_{\mathrm{end}}(t'_2)-\mathbf P_{\mathrm{end}}(t'_1)\right\|_2,\\
\Delta\ell
&=\ell(0)-\ell(-T_{\mathrm{his}}).
\end{aligned} 
\label{eq_obs_motion}
\end{equation}
Based on these two quantities, the safety layer selects the appropriate weight vector \(\boldsymbol{\omega}^{(i_m')}\) from the \(n_m\) avoidance preference weight vectors. Once the recovery criterion in \eqref{swtich} is met, the safety layer reverts to the common weight vector.

Let \(\boldsymbol{\omega}_{\mathrm{sel}}\) denote the weight vector selected at the current planning update and \(\mathcal{I}_{\mathrm{feas}}\) the index set of feasible candidate trajectories. If \(\mathcal{I}_{\mathrm{feas}}\neq\varnothing\), the index of the feasible candidate with the lowest total cost is given by
\begin{equation}
i_m^*=
\underset{{i_m\in\mathcal{I}_{\mathrm{feas}}}}{\arg\min}
\left[
\psi_{\mathrm{ter}}^{(i_m)}(T)
+\int_0^T
\boldsymbol{\omega}_{\mathrm{sel}}^{\mathrm T}
\boldsymbol{\phi}_{\mathrm{tra}}^{(i_m)}(t)\,\mathrm dt
\right],
\label{eq:candidate_selection}
\end{equation}
where \(\psi_{\mathrm{ter}}^{(i_m)}(T)\) and \(\boldsymbol{\phi}_{\mathrm{tra}}^{(i_m)}(t)\) denote the terminal cost and the vector of running-cost terms for candidate \(i_m\), respectively. If \(\mathcal{I}_{\mathrm{feas}}=\varnothing\), the planner generates a new batch of candidate trajectories by resampling the initial noise, and the safety layer checks their feasibility. This process is repeated until \(\mathcal{I}_{\mathrm{feas}}\neq\varnothing\), after which \eqref{eq:candidate_selection} is applied.

The BCR executes the selected actuation-rate trajectory only over the first interval \(t\in[0,\Delta t]\), where \(\Delta t\) denotes the planning update interval. The rod lengths \(\mathbf{L}^{(i_m^*)}(\Delta t)\) are obtained by integrating the selected rates over this interval, starting from the current rod lengths. The planner updates the local condition window \(\mathbf C\) using the latest BCR state and obstacle pose and replans. This cycle continues until the BCR reaches the target pose.

\begin{table}[t]
\centering
\caption{Model, Planning, and Training Parameters}
\label{tab:sim_parameters}
\footnotesize
\setlength{\tabcolsep}{2pt}
\renewcommand{\arraystretch}{1.08}

\newcommand{\paramgroup}[1]{%
  \multicolumn{3}{c}{\textbf{#1}} \\
  \hline
  \textbf{Sym.} & \textbf{Description} & \textbf{Value} \\
  \hline
}

\begin{tabular*}{\columnwidth}{@{\extracolsep{\fill}}ccc@{}}
\toprule
\paramgroup{Model and Numerical Parameters}

$L$ & BCR length [mm] &
  $L=L_1+L_2,\ L_1\in[0,50],\ L_2\in[0,50]$ \\

$L_{\max}$ & Max. length [mm] & $100$ \\

$\boldsymbol{\gamma}(s)$ & Shear/extension strain &
  $[0,0,1]^{\mathrm T}$ \\

$\boldsymbol{\rho}_{j,i}$ & Rod offsets [mm] &
  $\begin{gathered}[c]
    \scriptstyle j=1,\ i=1,\ldots,4:\;
    4.50\left[\begin{smallmatrix}
       1 & 0 & -1 & 0 \\
       0 & 1 & 0 & -1 \\
       0 & 0 & 0 & 0
    \end{smallmatrix}\right] \\
    \scriptstyle j=1,2,\ i=5,\ldots,8:\;
    2.50\left[\begin{smallmatrix}
       1 & -1 & -1 & 1 \\
       1 & 1 & -1 & -1 \\
       0 & 0 & 0 & 0
    \end{smallmatrix}\right]
  \end{gathered}$ \\

$\mathbf K(s)$ &
  \begin{tabular}[c]{@{}c@{}}
    Equivalent stiffness\\[-1pt]
    $[\mathrm{N\,mm^2}]$
  \end{tabular} &
  \begin{tabular}[c]{@{}c@{}}
    $s\in S_1:\;[0,0,0,3.15\mathrm{e}5,3.15\mathrm{e}5,
      7.71\mathrm{e}2]^{\mathrm T}$\\[-1pt]
    $s\in S_2:\;[0,0,0,5.65\mathrm{e}4,5.65\mathrm{e}4,
      2.85\mathrm{e}2]^{\mathrm T}$
  \end{tabular} \\

$\mu(s)$ & Linear density [g/m] &
  $s\in S_1:\ 92.34,\quad s\in S_2:\ 33.64$ \\

$\mathbf g$ & Gravity $[\mathrm{m/s^2}]$ &
  $[0,9.81,0]^{\mathrm T}$ \\

$n_a$ & Coeffs./strain component & $4$ \\

$\varpi_{\max}$ & Max. damping factor &
  $6.38\times10^{-5}$ \\

$\vartheta_{\mathrm{th}}$ & Singular value threshold &
  $2.13\times10^{-4}$ \\

\hline
\paramgroup{Planning and Collision Checking}

$r_{\mathrm{obs}}$ & Arthroscope radius [mm] & $3$ \\
$n_q$ & BCR capsule count & $23$ \\
$r_{i_q}^{\mathrm{que}}$ & Query radius [mm] & $4$ \\
$d_{\mathrm{safe}}$ & Min. clearance [mm] & $3$ \\
$d_{\mathrm{ref}}$ & Desired clearance [mm] & $6$ \\
$n_m$ & Avoidance modes & $4$ \\
$T$ & Prediction horizon [s] & $1$ \\
$T_{\mathrm{his}}$ & History window [s] & $0.50$ \\
$\Delta t$ & Update interval [ms] & $50$ \\

\hline
\paramgroup{Training Parameters}

$n_{\mathcal{D}}$ & Expert trajectory count & $400$ \\
$\lambda_{\mathrm{FK}}$ & FK loss weight & $0.10$ \\
$\lambda_{\mathrm{ori}}$ & Direction error weight & $1$ \\

\bottomrule
\end{tabular*}
\end{table}

\begin{figure*} [t] %若为figure*则占用双栏，不用则占用单栏。后面的[]是控制参数[h-当前位置，t-顶端，b-底部，p-浮动状态]
	\centering
	\includegraphics[scale=0.5]{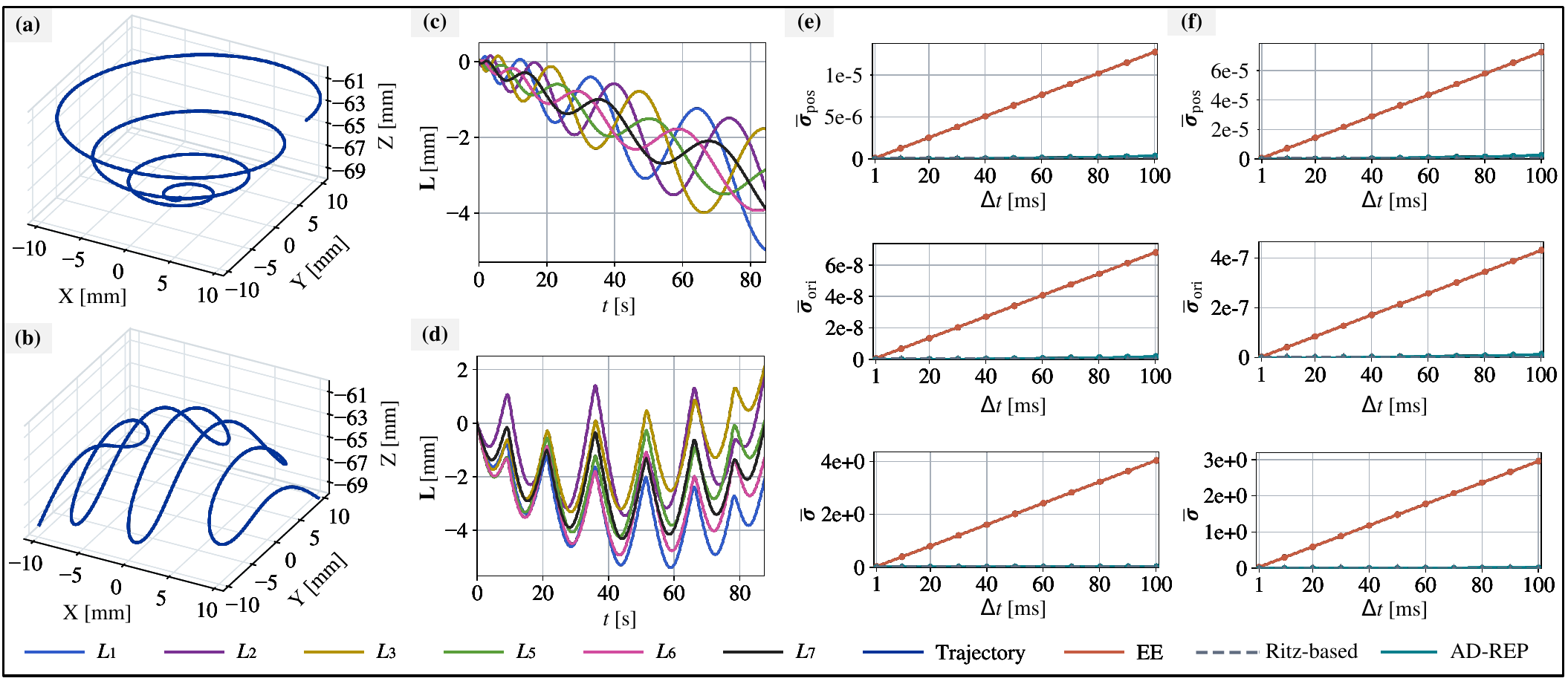} %插入图像，大括号中表示的是：指定文件名。[]中表示图的缩放系数。
	\centering %居中
	\caption{Numerical validation of the AD-REP method. (a) and (b) Spatial spiral and polyline trajectories, respectively. (c) and (d) Corresponding action trajectories. (e) and (f) Position and direction errors and KKT residuals for different numerical integration step sizes.}
	\label{Fig_num} 
\end{figure*}

\section{SIMULATIONS AND RESULTS}
\label{section_5}
In this section, the geometrically reduced model and AD-REP are evaluated for accuracy and computational efficiency. DRK-Flow is then evaluated in MuJoCo with noisy pose measurements and compared with baseline planners in terms of transition success, collision avoidance, and planning time under different arthroscope motions. An ablation study assesses the contributions of mode alignment and physics-informed consistency regularization in MP-CRF.

\subsection{Simulation Setup}

The simulations were conducted using Python 3.10 and MuJoCo on a Windows workstation equipped with an Intel Core i7-14700K processor (3.40 GHz) and 32 GB of RAM. The maximum speed of the BCR tip was set to 1.50 mm/s. The model, planning, and training parameters are summarized in Table~\ref{tab:sim_parameters}. The MP-CRF generator was trained using AdamW with a learning rate of \(10^{-4}\). At each planning update, the MP-CRF generator produced candidate action trajectories from the local condition window using eight steps of ODE integration.

\begin{table}[t]
    \centering
    \caption{Comparison of the original multi-rod and equivalent two-rod models, both solved using the OPT-NR method.}
    \label{tab:model_equivalence}
    \renewcommand{\arraystretch}{1.15}
    \setlength{\tabcolsep}{2.5pt}
    \begin{tabular}{@{}llccc@{}}
        \toprule
        Traj.
        & Model
        & \shortstack{$\bar\sigma_{\mathrm{pos}}$}
        & \shortstack{$\bar\sigma_{\mathrm{ori}}$}
        & Time [ms] \\
        \midrule
        
        \multirow{2}{*}{Spiral}
        & Original multi-rod model
        & --
        & --
        & 4747.14 \\
        
        & Geometric reduction model
        & $4.62\times10^{-5}$
        & $2.21\times10^{-9}$
        & 976.55 \\
        \midrule
        
        \multirow{2}{*}{Polyline}
        &  Original multi-rod model
        & --
        & --
        & 4885.98 \\
        
        & Geometric reduction model
        & $1.78\times10^{-5}$
        & $1.24\times10^{-9}$
        & 997.72 \\
        
        \bottomrule
    \end{tabular}
\end{table}

\begin{table}[t]
    \centering
    \caption{Comparison of solution accuracy and computational efficiency
    at $\Delta t=50\,\mathrm{ms}$.}
    \label{tab:solver_comparison}
    \renewcommand{\arraystretch}{1.15}
    \setlength{\tabcolsep}{3pt}

    \begin{tabular}{@{}llcccc@{}}
        \toprule
        \multicolumn{1}{@{}c}{\textbf{Traj.}}
        & \multicolumn{1}{c}{\textbf{Method}}
        & {$\bar{\sigma}_{\mathrm{pos}}$}
        & {$\bar{\sigma}_{\mathrm{ori}}$}
        & {$\bar{\sigma}$}
        & \textbf{Time [ms]} \\
        \midrule

        \multirow{5}{*}{Spiral}
        & Ritz     & -- & -- & -- & 976.55 \\
        & Galerkin & -- & -- & -- & 2102.33 \\
        & SH       & -- & -- & -- & 716.38 \\
        & EE
        & $6.38\times10^{-6}$
        & $3.41\times10^{-8}$
        & 2.02
        & 0.42 \\
        & AD-REP
        & $9.41\times10^{-8}$
        & $4.69\times10^{-10}$
        & $3.47\times10^{-3}$
        & 0.42 \\
        \midrule

        \multirow{5}{*}{Polyline}
        & Ritz     & -- & -- & -- & 997.72 \\
        & Galerkin & -- & -- & -- & 2075.45 \\
        & SH       & -- & -- & -- & 697.29 \\
        & EE
        & $3.64\times10^{-5}$
        & $2.16\times10^{-7}$
        & 1.48
        & 0.42 \\
        & AD-REP
        & $6.37\times10^{-7}$
        & $3.31\times10^{-9}$
        & $2.64\times10^{-3}$
        & 0.42 \\

        \bottomrule
    \end{tabular}
\end{table}

\subsection{Numerical Validation of the Model and Solution Method}
\subsubsection{Evaluation Metrics} 

The geometric and computational reductions were evaluated using the same actuation-length inputs \(\mathbf L(t)\) for the spatial spiral [see Fig.~\ref{Fig_num}\textcolor{darkred}{(a) and (c)}] and polyline trajectories [see Fig.~\ref{Fig_num}\textcolor{darkred}{(b) and (d)}]. Four metrics were adopted: normalized position and axial direction errors along the BCR centerline, KKT residual, and mean computation time per configuration evaluation. At each time \(t\), the maximum position and axial direction errors over the \(n_q=23\) sampled centerline points were computed as $
e_{\mathrm{pos}}(t)
= \max\limits_{i_q}
  \left\|\mathbf P_{i_q}(t)-\mathbf P_{i_q}^{\mathrm{ref}}(t)\right\|_2$, $e_{\mathrm{ori}}(t)
=\max\limits_{i_q}\arccos\!\left[
\big(\mathbf R_{i_q}(t)\mathbf e_3\big)^{\mathrm T}
\mathbf D_{i_q}^{\mathrm{ref}}(t)\right]$. Over the evaluation period \(T_{\mathrm{eva}}\), \(T_{\mathrm{eva}}\), the root-mean-square errors (RMSEs) of the first three metrics were calculated as follows
\begin{equation}
\begin{aligned}
\bar{\sigma}_{\mathrm{pos}}
&=\frac{1}{L_{\max}}
\sqrt{\frac{1}{T_{\mathrm{eva}}}
\int_0^{T_{\mathrm{eva}}}e_{\mathrm{pos}}^2(t)\,\mathrm dt},\\[3pt]
\bar{\sigma}_{\mathrm{ori}}
&=\frac{1}{\pi}
\sqrt{\frac{1}{T_{\mathrm{eva}}}
\int_0^{T_{\mathrm{eva}}}e_{\mathrm{ori}}^2(t)\,\mathrm dt},\\[3pt]
\bar{\sigma}
&=\sqrt{\frac{1}{T_{\mathrm{eva}}}
\int_0^{T_{\mathrm{eva}}}\|\boldsymbol{\sigma}(t)\|_2^2\,\mathrm dt}.
\end{aligned}
\label{eq:evaluation_metrics}
\end{equation}
where \(\mathbf P_{i_q}^{\mathrm{ref}}(t)\) and \(\mathbf D_{i_q}^{\mathrm{ref}}(t)\) denote the reference position and unit axial direction at the corresponding centerline point, respectively, both expressed in global frame. The position and direction errors were normalized by \(L_{\max}\) and \(\pi\), respectively.

\subsubsection{Validation of the Geometrically Reduced Model} To evaluate the advantages of the geometrically reduced model, both models were solved using the Ritz-based method \cite{ZJ} with Newton–Raphson iterations under identical rod-length input sequences, and the original multi-rod model was used as the numerical reference. As reported in Table~\ref{tab:model_equivalence}, small discrepancies in the predicted positions and axial directions at the sampled centerline points were obtained for both trajectories, while speedups of approximately \(4.86\times\) and \(4.90\times\) were achieved for the spatial spiral and polyline trajectories, respectively. Thus, the reduced model closely reproduced the centerline positions and axial directions predicted by the original model at a substantially lower computational cost.

\subsubsection{Comparison of Numerical Solution Methods}
To evaluate solution accuracy, numerical stability, and computational efficiency, the proposed AD-REP method is compared with the EE method and three representative pointwise equilibrium computation methods. Within the Lagrangian framework, the Ritz-based method \cite{ZJ,194} reduces the equilibrium problem to a finite-dimensional constrained minimization of potential energy. Within the Newton–Euler framework, the Galerkin-based method \cite{QD} discretizes the equilibrium equations, while the shooting-based method (SH) \cite{Tummers2023Cosserat,kheradmand2026comprehensive,boyer2023statics} solves the corresponding Cosserat-rod boundary-value problem. At each actuation step after the first, the three pointwise equilibrium computation methods were initialized with their respective converged solutions from the previous step. All methods are evaluated using the same physical parameters, boundary conditions, and actuation trajectories.

A step-size sensitivity analysis is first conducted. For each tested time-integration step size \(\Delta t\) used for equilibrium-state propagation, the residual-correction gain of AD-REP is set to satisfy \(\eta\Delta t=1\), which satisfies the stability condition in \eqref{eq:scl}. Because the BCR configuration predictions obtained using the pointwise equilibrium computation method have been experimentally validated \cite{ZJ,QD,Tummers2023Cosserat,kheradmand2026comprehensive,boyer2023statics}, its converged solutions are used as the numerical reference. For both AD-REP and EE, the normalized RMSEs of the centerline position and axial direction and the root-mean-square KKT equilibrium residual are computed over each complete actuation trajectory according to \eqref{eq:evaluation_metrics} [see Fig.~\ref{Fig_num}\textcolor{darkred}{(e) and (f)}]. The boundary-condition residual of SH is not included in the KKT residual comparison because the two residuals correspond to different equation systems. As shown in Fig.~\ref{Fig_num}\textcolor{darkred}{(e) and (f)}, the centerline positions and axial directions predicted by AD-REP closely agree with those of the converged Ritz-based reference solutions for both input sequences across the tested integration step sizes. As \(\Delta t\) increases, the position and direction errors and KKT residuals of EE increase substantially, whereas those of AD-REP remain low for both trajectories. These results are consistent with the numerical stability analysis in \eqref{eq:Taylor_expansion}, indicating that residual feedback effectively suppresses the accumulation of numerical errors.

\begin{table}[t]
    \centering
    \caption{State-dependent selection of running-cost weights.}
    \label{tab:state_dependent_weights}
    \renewcommand{\arraystretch}{1.15}
    \setlength{\tabcolsep}{3pt}

    \begin{tabular*}{\columnwidth}
        {@{\extracolsep{\fill}}cc>{\centering\arraybackslash}p{0.54\columnwidth}@{}}
        \toprule
        \textbf{Scenario}
        & \makecell[c]{\textbf{Selection}\\\textbf{criteria [mm]}}
        & \multicolumn{1}{c@{}}{\textbf{Weight vector}} \\
        \midrule

        \makecell{Nominal\\planning}
        & \makecell{No intrusion or\\\eqref{swtich} satisfied}
        & $\boldsymbol{\omega}^{\mathrm{com}}=[1,\allowbreak
           0,\allowbreak 0,\allowbreak 0,\allowbreak 0,\allowbreak
           0.85,\allowbreak 2.00\mathrm{e}4,\allowbreak
           1.30\mathrm{e}5]^{\mathrm T}$ \\

        \makecell{Small-amplitude\\jitter}
        & $D_{\mathrm{obs}}\leq 2$
        & $\boldsymbol{\omega}^{(1)}=[1,\allowbreak
           0,\allowbreak 0,\allowbreak 0,\allowbreak 0,\allowbreak
           0.85,\allowbreak 2.00\mathrm{e}4,\allowbreak
           1.30\mathrm{e}5]^{\mathrm T}$ \\

        \makecell{Large-amplitude\\jitter}
        & $2<D_{\mathrm{obs}}\leq 4$
        & $\boldsymbol{\omega}^{(2)}=[1,\allowbreak
           1.50\mathrm{e}6,\allowbreak 0,\allowbreak 0,\allowbreak
           0,\allowbreak 0.85,\allowbreak 2.00\mathrm{e}4,\allowbreak
           1.30\mathrm{e}5]^{\mathrm T}$ \\

        Axial insertion
        & \makecell{$D_{\mathrm{obs}}>4$,\\$\Delta\ell>6$}
        & $\boldsymbol{\omega}^{(3)}=[1,\allowbreak
           0,\allowbreak 1.00\mathrm{e}4,\allowbreak 0,\allowbreak
           0,\allowbreak 0.85,\allowbreak 2.00\mathrm{e}4,\allowbreak
           1.30\mathrm{e}5]^{\mathrm T}$ \\

        Pitching motion
        & \makecell{$D_{\mathrm{obs}}>4$,\\$\Delta\ell\leq 6$}
        & $\boldsymbol{\omega}^{(4)}=[1,\allowbreak
           0,\allowbreak 0,\allowbreak 1.00\mathrm{e}6,\allowbreak
           0,\allowbreak 0.85,\allowbreak 2.00\mathrm{e}4,\allowbreak
           1.30\mathrm{e}5]^{\mathrm T}$ \\

        \bottomrule
    \end{tabular*}
\end{table}

Based on the step-size sensitivity analysis, the methods were compared at a time-integration step size of \(\Delta t=50\,\mathrm{ms}\), corresponding to the target planning update rate of \(20\,\mathrm{Hz}\) [see Table~\ref{tab:solver_comparison}]. On both the spiral and polyline trajectories, the positions and axial directions predicted by AD-REP at the sampled centerline points agreed closely with the converged Ritz-based solutions used as numerical references. The normalized position and direction errors did not exceed \(6.37\times10^{-7}\) and \(3.31\times10^{-9}\), respectively, on either trajectory. On the spiral trajectory, the centerline position error, axial direction error, and KKT residual obtained with EE were approximately \(67.8\times\), \(72.7\times\), and \(582\times\) the corresponding AD-REP values. On the polyline trajectory, the corresponding ratios were approximately \(57.1\times\), \(65.3\times\), and \(561\times\).

AD-REP achieved this accuracy with a mean computation time of 0.42 ms per step on both trajectories. On the spiral and polyline trajectories, respectively, AD-REP achieved speedups of approximately \(2325.1\times\) and \(2375.5\times\) over the Ritz-based method, \(5005.5\times\) and \(4941.5\times\) over the Galerkin-based method, and \(1705.7\times\) and \(1660.2\times\) over the shooting-based method.

Overall, AD-REP achieved accuracy comparable to that of the iterative solvers in predicting centerline positions and axial directions, while substantially reducing the computation time per configuration evaluation.

\begin{table*}[t]
    \centering
    \caption{Comparison of planning methods under different obstacle scenarios.}
    \label{tab:planner_comparison}
 
    \renewcommand{\arraystretch}{1.15}
    \setlength{\tabcolsep}{2pt}

    \newcommand{\plannerhead}[1]{%
        {\bfseries
         \begin{tabular}[c]{@{}c@{}}#1\end{tabular}}%
    }

    \begin{tabular*}{\textwidth}{@{\extracolsep{\fill}}ll*{8}{c}@{}}
        \toprule
        \multicolumn{1}{@{}c}{\plannerhead{Dynamic\\Scenario}}
        & \multicolumn{1}{c}{\plannerhead{Method}}
        & \plannerhead{Success\\rate\\$M_{\mathrm{sr}}$ [\%]}
        & \plannerhead{Collision\\rate\\$M_{\mathrm{cr}}$ [\%]}
        & \plannerhead{Unreached\\rate\\$M_{\mathrm{ur}}$ [\%]}
        & \plannerhead{Min.\\clearance\\$M_{\mathrm{mc}}$ [mm]}
        & \plannerhead{Path\\length\\$M_{\mathrm{pl}}$ [mm]}
        & \plannerhead{Mean deployed\\length\\$M_{\mathrm{dl}}$ [mm]}
        & \plannerhead{Segment\\length deviation\\$M_{\mathrm{ld}}$ [mm]}
        & \plannerhead{Per-step\\planning time\\$M_{\mathrm{pt}}$ [ms]} \\
        \midrule

        \multirow{5}{*}{\shortstack[l]{Small-amplitude\\jitter}}
        & MPC             & 99 &  1 &  0 & 2.35 &  65.36 & 48.43  &  2.86 & 1711.23 \\
        & BC-MLP          & 86 &  4 & 10 & 3.80 &  66.41 &  46.36 & 2.83  &   21.84 \\
        & DDPM            & 97 &  1 &  2 & 4.42 &  70.30 &  44.14 &  4.68 & 1502.59 \\
        & DDIM            & 96 &  1 &  3 & 3.89 &  67.86 &  44.43 &  4.50 &  125.64 \\
        & DRK-Flow (\(\boldsymbol{\omega}^{(1)}\)) & \textbf{99} &  0 &  1 & 2.61 &  \textbf{64.97} &  48.07 &  2.40 &   34.13 \\
        \midrule

        \multirow{5}{*}{\shortstack[l]{Large-amplitude\\jitter}}
        & MPC             & 85 &  15 &  0 & 0.26 &  64.92 & 48.71  & 2.58  & 1654.33 \\
        & BC-MLP          & 70 & 13 & 17 & 3.91 &  66.94 &  47.59 &  3.36 &   21.99 \\
        & DDPM            & 90 &  4 &  6 & 4.38 &  68.78 & 48.11  &  2.57 & 1478.96 \\
        & DDIM            & 83 &  8 &  9 & 3.16 &  66.19 &  46.85 & 3.80  &  126.26 \\
        & DRK-Flow (\(\boldsymbol{\omega}^{(2)}\)) & \textbf{97} &  1 &  2 & \textbf{5.21} &  69.43 & 49.87 & 2.53  &   34.53 \\
        \midrule

        \multirow{5}{*}{Axial insertion}
        & MPC             & 97 &  3 &  0 & 2.25 & 71.62  & 50.33  &  2.71 & 1661.07 \\
        & BC-MLP          & 75 & 10 & 15 & 2.87 &  67.48 &  45.59 &  4.13 &   22.09 \\
        & DDPM            & 95 &  2 &  3 & 3.56 &  66.33 &  45.74 &  4.25 & 1481.31 \\
        & DDIM            & 85 &  7 &  8 & 4.17 &  68.28 & 46.56  &  4.07 &  123.74 \\
        & DRK-Flow (\(\boldsymbol{\omega}^{(3)}\)) & \textbf{98} &  0 &  2 & 3.22 &  70.31 & \textbf{42.55}  & 5.36  &   34.72 \\
        \midrule

        \multirow{5}{*}{Pitching}
        & MPC             & 98 &  2 &  0 & 2.29 &  66.51 & 49.34  &  3.04 & 1698.04 \\
        & BC-MLP          & 74 & 12 & 14 & 5.35 &  66.53 &  48.99 & 2.87  &   21.31 \\
        & DDPM            & 95 &  2 &  3 & 3.88 &  67.58 &  48.20 &  3.45 & 1491.55 \\
        & DDIM            & 87 &  5 &  8 & 5.31 &  67.62 & 50.26  &  2.55 &  118.52 \\
        & DRK-Flow (\(\boldsymbol{\omega}^{(4)}\)) & \textbf{98} &  1 &  1 & 4.41 &  66.06 &  49.14 &  \textbf{1.32} &   34.31 \\
        \midrule

        \multirow{5}{*}{\shortstack[l]{Repeated\\intrusions}}
        & MPC             & 95 &  5 &  0 & 2.08 &  67.92 &  49.91 & 2.41  & 1701.25 \\
        & BC-MLP          & 71 & 15 & 14 & 2.40 &  71.48 & 48.27  & 2.36  &   21.64 \\
        & DDPM            & 89 &  4 &  7 & 2.95 &  68.13 &  49.67 & 2.17  & 1497.65 \\
        & DDIM            & 81 &  9 & 10 & 2.55 & 68.09  &  49.69 & 2.08  &  124.66 \\
        & DRK-Flow (Multiple) & \textbf{96} &  2 &  2 & 3.85 & 70.95  & 49.53  & 1.99  &   34.25 \\
        \bottomrule
    \end{tabular*}
\end{table*}

\subsection{Comparison of Motion Planning Algorithms}
\subsubsection{Expert Data Setup}
The expert dataset was generated offline using the MEDG policy. A nominal trajectory to the target defect was first generated using the common running-cost weights \(\boldsymbol{\omega}^{\mathrm{com}}\) in Table~\ref{tab:state_dependent_weights}. The arthroscope was then placed at a sampled pose that obstructed the nominal trajectory and remained stationary throughout the avoidance maneuver. From the same BCR and arthroscope states at intrusion, the MEAG policy solved the continuous-time optimization problem in \eqref{eq:mpc_prior} separately for each of the \(n_m=4\) avoidance modes using the corresponding weights in Table~\ref{tab:state_dependent_weights}. Once the recovery criterion in equation \eqref{swtich} was met, the common weight vector \(\boldsymbol{\omega}^{\mathrm{com}}\) was restored for subsequent receding-horizon planning. The same avoidance procedure was applied whenever the arthroscope re-entered the BCR’s planned trajectory. Planning continued until the BCR tip reached the target defect. The resulting dataset $\mathcal{D}$ comprised $n_{\mathcal{D}}=400$
expert state--action trajectories reflecting distinct avoidance preferences,
with 80\% used for training and 20\% for validation.
\subsubsection{Test Scenarios and Evaluation Metrics}
\begin{figure} [t] %若为figure*则占用双栏，不用则占用单栏。后面的[]是控制参数[h-当前位置，t-顶端，b-底部，p-浮动状态]
	\centering
	\includegraphics[scale=0.5]{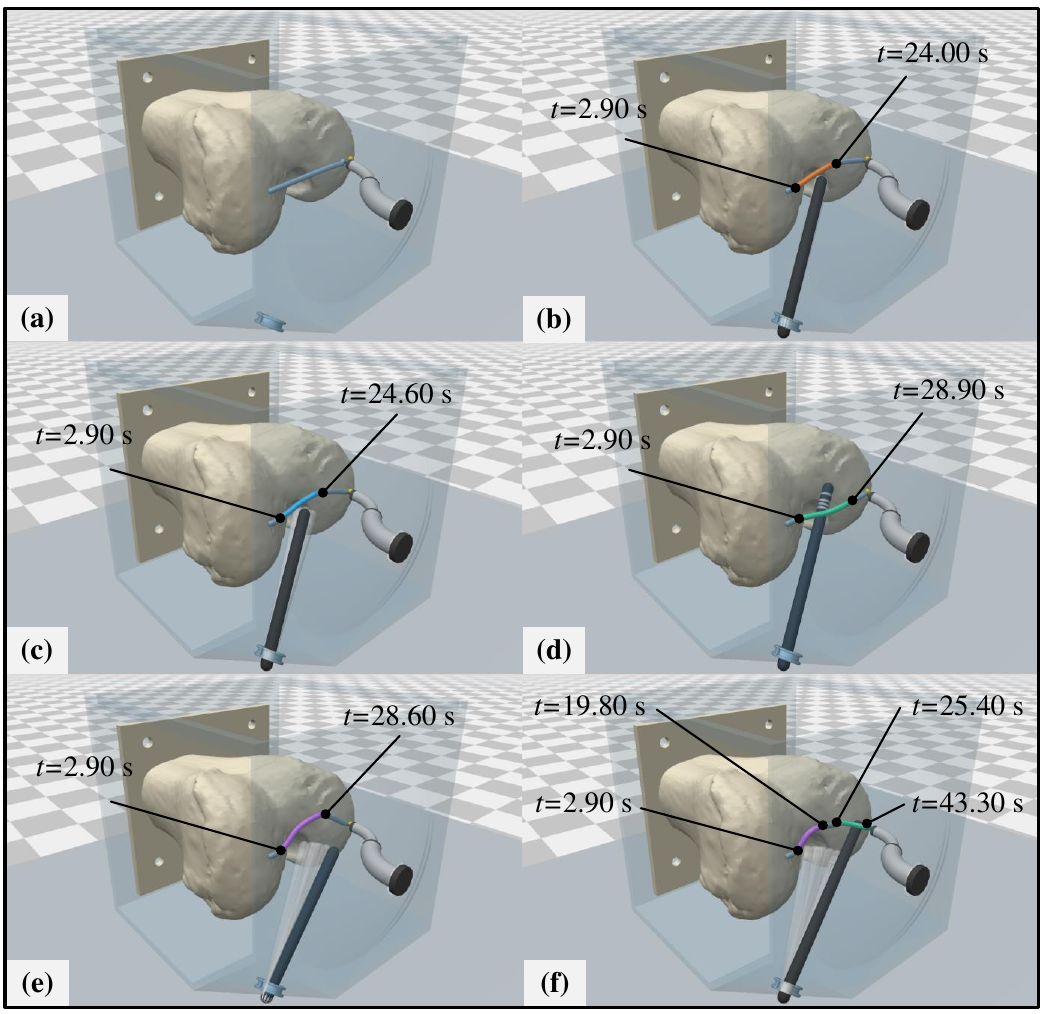} %插入图像，大括号中表示的是：指定文件名。[]中表示图的缩放系数。
	\centering %居中
	\caption{Representative closed-loop defect-to-defect transitions of the BCR in MuJoCo using DRK-Flow. (a) Obstacle-free reference case. (b) Small-amplitude jitter. (c) Large-amplitude jitter. (d) Axial insertion. (e) Pitching motion. (f) Repeated intrusions.}
	\label{Fig_mujoco} 
\end{figure}

All motion planning tests were conducted in MuJoCo \cite{shentu2026rigidbody}. Each planner was evaluated on BCR defect-to-defect transitions under five arthroscope motion scenarios, including small-amplitude jitter, large-amplitude jitter, axial insertion, pitching motion, and repeated intrusions. Since the arthroscope remained stationary during each avoidance maneuver in the expert demonstrations, these five scenarios were designed to evaluate the generalization capability of DRK-Flow to arthroscope motions unseen during training. To model potential sensor errors in the closed-loop validation trials, Gaussian noise drawn from \(\mathcal{N}(\mathbf{0},\nu^2\mathbf{I})\) with \(\nu=0.5~\mathrm{mm}\) was added to the BCR and arthroscope position measurements \cite{Mei2025EMNoise}. For each condition, $N_{\mathrm{total}}=100$ cases were randomly generated to evaluate planning performance. Representative DRK-Flow trials are shown in Fig.~\ref{Fig_mujoco}\textcolor{darkred}{(a)} for the obstacle-free reference case and in Fig.~\ref{Fig_mujoco}\textcolor{darkred}{(b)-(f)} for the five arthroscope motion scenarios.

\begin{table}[t]
    \centering
    \caption{Ablation Study of Mode Alignment and Kinetostatic-Informed Consistency}
    \label{tab:crf_ablation}
    \footnotesize
    \setlength{\tabcolsep}{3pt}

    \begin{tabular*}{\columnwidth}{@{\extracolsep{\fill}}lccc@{}}
        \toprule
        \textbf{Method}
        & \textbf{Success rate [\%]}
        & \textbf{Collision rate [\%]}
        & \textbf{Unreached rate [\%]} \\
        \midrule
        CRF    & 91.40 & 3.80 & 4.80 \\
        P-CRF  & 94.20 & 3.40 & 2.40 \\
        M-CRF  & 95.20 & 1.20 & 3.60 \\
        MP-CRF & 97.60 & 0.80 & 1.60 \\
        \bottomrule
    \end{tabular*}
\end{table}

Eight metrics were adopted to evaluate the overall planning performance, namely success rate, collision rate, unreached rate, path length, minimum clearance, mean deployed length, root-mean-square segment length deviation, and mean per-step planning time. These metrics are defined as follows.
\begin{equation}
\begin{aligned}
M_{\mathrm{sr}}&=\frac{N_{\mathrm{suc}}}{N_{\mathrm{total}}}\times100\%,\quad
M_{\mathrm{cr}}=\frac{N_{\mathrm{col}}}{N_{\mathrm{total}}}\times100\%,\\
M_{\mathrm{ur}}&=\frac{N_{\mathrm{unr}}}{N_{\mathrm{total}}}\times100\%, \quad M_{\mathrm{mc}}=\min_t d_{\min}(t), \\
M_{\mathrm{pl}}&=\int_{0}^{T_{\mathrm{exe}}}
\left\|\frac{\mathrm{d}\mathbf{P}(L(t),t)}
{\mathrm{d}t}\right\|_2\,\mathrm{d}t,\\
M_{\mathrm{dl}}&=\frac{1}{T_{\mathrm{av}}}
\int_{\mathcal{T}_{\mathrm{av}}}L(t)\,\mathrm{d}t,\\
M_{\mathrm{ld}}&=\sqrt{\frac{1}{2T_{\mathrm{av}}}
\int_{\mathcal{T}_{\mathrm{av}}}
\sum_{j=1}^{2}
[L_j(t)-L_{j,\mathrm{obs}}]^2\,\mathrm{d}t}.
\end{aligned}
\label{eq:success_rate}
\end{equation}
Here, \(N_{\mathrm{suc}}\), \(N_{\mathrm{col}}\), and \(N_{\mathrm{unr}}\) denote the numbers of successful, collision, and unreached trials, respectively, among \(N_{\mathrm{total}}\) trials. A trial is classified as successful if the target pose is reached without collision, as a collision if contact occurs, and as unreached if the target is not reached within the prescribed limit without collision. \(T_{\mathrm{exe}}\) denotes the total execution time of a trial. \(M_{\mathrm{pl}}\) represents the cumulative distance traveled by the BCR tip and is evaluated only for successful trials. \(M_{\mathrm{mc}}\) is the minimum of \(d_{\min}(t)\) over all recorded execution times. \(\mathcal{T}_{\mathrm{av}}\) denotes the union of all avoidance intervals, and \(T_{\mathrm{av}}\) denotes their total duration. \(M_{\mathrm{dl}}\) and \(M_{\mathrm{ld}}\) characterize the deployed length and segment length preservation during obstacle avoidance, respectively. For each method and scenario, \(M_{\mathrm{pt}}\) denotes the mean wall-clock time per planning update across all trials.

\subsubsection{Baseline Planners and Comparative Results} To evaluate the effectiveness of the proposed method, the following representative planning methods were selected for comparison. (1) MPC: An optimization-based planner \cite{Biegler2021NMPC}. (2) BC-MLP: A deterministic behavior-cloning planner \cite{Mandlekar2022WhatMatters}. (3) Denoising Diffusion Probabilistic Model (DDPM): A diffusion-based planner using 100 denoising steps \cite{Chi2025Diffusion}. (4) Denoising Diffusion Implicit Models (DDIM): An accelerated diffusion-based planner using 8 implicit sampling steps \cite{Chi2025Diffusion}.

    For a fair comparison, all methods were evaluated under identical simulation scenarios, initial states, target conditions, and actuation constraints. The BCR configuration was updated using AD-REP as described in \eqref{eq:stabilized_continuous_update}. For planners that could not sustain the target update rate of 20 Hz, the simulated BCR and obstacle remained stationary during planning and resumed motion once each plan was available. All data-driven methods were trained on the same MPC expert dataset
$\mathcal{D}$ defined in \eqref{eq:expert_dataset}, using identical
condition inputs and action representations. For DDPM, DDIM, and DRK-Flow, four candidate action sequences were generated at each online planning step, and the action was selected according to \eqref{eq:candidate_selection}.

\begin{figure} [t] %若为figure*则占用双栏，不用则占用单栏。后面的[]是控制参数[h-当前位置，t-顶端，b-底部，p-浮动状态]
	\centering
	\includegraphics[scale=0.5]{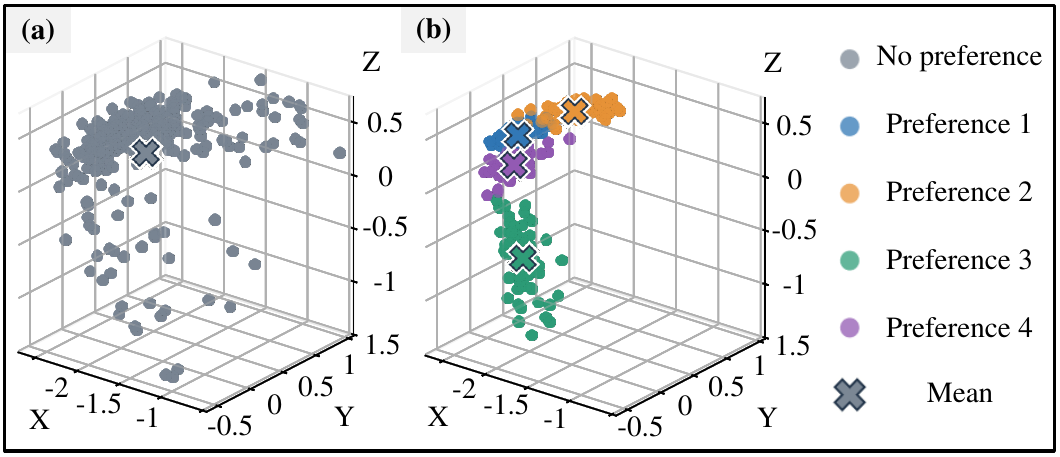} %插入图像，大括号中表示的是：指定文件名。[]中表示图的缩放系数。
	\centering %居中
	\caption{Effect of mode alignment on the distribution of predicted BCR tip positions at \(t=1\,\mathrm{s}\). (a) Standard RF. (b) Mode-aligned RF.}
	\label{Fig_ablation_mode} 
\end{figure}

As shown in Table \ref{tab:planner_comparison}, success rates were generally higher under small-amplitude obstacle jitter. In scenarios involving large-amplitude jitter, axial insertion, pitching motion, or repeated intrusions, unpredictable obstacle motion may have increased the risks of collision and failure to reach the target. DRK-Flow adapted its avoidance behavior to different arthroscope motions. Among the learning-based methods, it achieved the highest success rate and the lowest collision rate in each of the five scenarios, with an overall success rate of 97.6\%. These results support the effectiveness of its generated avoidance actions in guiding the BCR to the target within the confined workspace.

Although the deterministic regression baseline BC-MLP had the shortest per-step planning time, it achieved lower success rates. This may reflect the limitations of deterministic regression in representing multiple feasible actions under the same local conditions. In some BC-MLP trials, the BCR failed to reach the target despite remaining collision-free, suggesting difficulty sustaining goal-directed progress under dynamic disturbances. Compared with BC-MLP, DDPM and DDIM achieved higher success rates, lower collision rates, and lower unreached rates, although iterative denoising incurred greater computational costs. Under the tested configuration, DDIM provided faster planning than DDPM, albeit with lower success rates.  DRK-Flow achieved per-step planning speedups of approximately 42.70–44× and 3.50–3.70× over DDPM and DDIM, respectively, while maintaining high success rates. DRK-Flow achieved an overall success rate
comparable to that of MPC, with a $47.80-50.10\times$ speedup. These results indicate that DRK-Flow can guide the BCR past a moving arthroscope to the target defect while keeping per-step planning times short.

\begin{figure} [t] %若为figure*则占用双栏，不用则占用单栏。后面的[]是控制参数[h-当前位置，t-顶端，b-底部，p-浮动状态]
	\centering
	\includegraphics[scale=0.51]{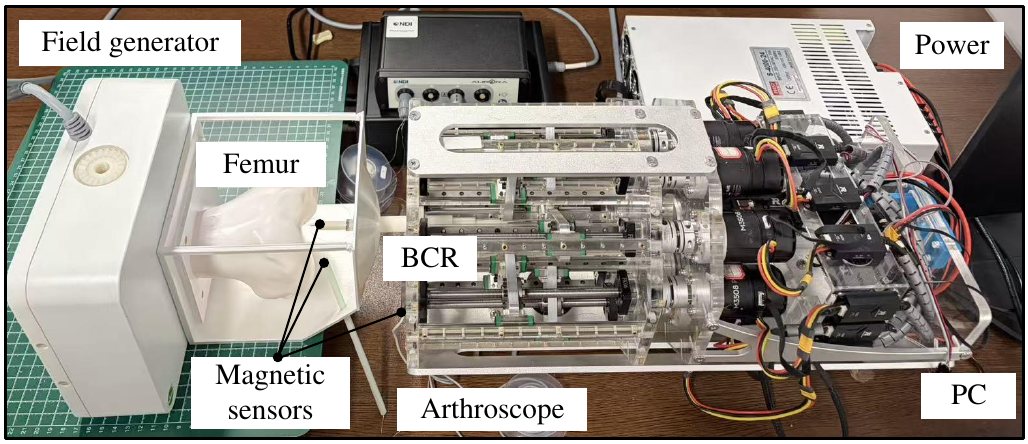} %插入图像，大括号中表示的是：指定文件名。[]中表示图的缩放系数。
	\centering %居中
	\caption{Experimental platform for validating DRK-Flow-based defect-to-defect transfer in simulated joint cavity.}
	\label{Fig_exp_set} 
\end{figure}

\subsubsection{Ablation Study}
To assess the contributions of mode alignment and kinetostatic-informed consistency to planning performance, four models were trained on the expert dataset described and evaluated on the same 500 test cases across five scenarios in Section~\ref{section_5}\textcolor{darkred}{-C}. These included the standard CRF, physics-informed CRF (P-CRF), mode-aligned CRF (M-CRF), and MP-CRF. At each planning update, all four models generated four candidate actions and used the same safety layer for action selection. As shown in Table~\ref{tab:crf_ablation}, P-CRF reduced the unreached rate by 2.40 percentage points relative to the standard CRF, suggesting that incorporating BCR kinetostatics into action generation improves target reaching. The main improvement with M-CRF was a reduction of 2.60 percentage points in the collision rate relative to the same baseline.

To examine how mode alignment affects the coverage of avoidance preferences, Fig.~\ref{Fig_ablation_mode} compares the predicted BCR tip positions at \(t=1\,\mathrm{s}\) for candidate trajectories generated by the standard CRF and M-CRF under identical observations. All positions are expressed in the current BCR tip frame. The standard CRF draws independent samples from the full noise distribution. With only a few samples per planning update, several candidates may reflect the same avoidance preference, leaving other directions unrepresented. M-CRF samples separately from the noise partition assigned to each preference. The resulting tip positions cluster within each partition, with distinct mean positions across partitions. This pattern indicates that M-CRF can provide candidate actions for different avoidance directions even when only a few candidates are generated per update.

\section{EXPERIMENTAL VALIDATION}
\label{section_6}
In this section, the physical BCR platform is described, and DRK-Flow is evaluated in defect-to-defect transfer experiments to assess its ability to adapt trajectories online to arthroscope motion. Its planning capabilities are then compared with those reported for existing online planners for CRs.

\subsection{Experimental Setup}
To validate the feasibility of DRK-Flow for defect-to-defect transfer during minimally invasive intra-articular bioprinting, a physical experimental platform was established using the BCR prototype described in Section ~\ref{section_2}\textcolor{darkred}{-B} [see Fig. \ref{Fig_exp_set}]. A simulated joint cavity was fabricated using 3D printing, with separate insertion portals for the arthroscope and BCR. A 6-mm-diameter cylinder was used to simulate the arthroscope, and the geometric layout of the experimental setup was kept consistent with that in the simulation. Electromagnetic tracking sensors were attached to the arthroscope and BCR needle tip, and their poses were measured at 40 Hz using an electromagnetic tracking system (NDI Ltd., Waterloo, ON, Canada).

\begin{table}[t]
    \centering
    \caption{Quantitative Comparison of Online Motion Planners in Physical Experiments}
    \label{tab:physical_comparison}
    \footnotesize
    \renewcommand{\arraystretch}{1.12}
    \setlength{\tabcolsep}{2pt}

    \begin{tabular*}{\columnwidth}{@{\extracolsep{\fill}}cccccc@{}}
        \toprule
        \begin{tabular}{@{}c@{}}
            \textbf{Dynamic}\\
            \textbf{Scenario}
        \end{tabular}
        & \textbf{Method}
        & \textbf{Result}
        & \textbf{Metric}
        & \begin{tabular}{@{}c@{}}
            \textbf{Value}\\
            \textbf{[mm]}
          \end{tabular}
        & \begin{tabular}{@{}c@{}}
            \textbf{Max. latency}\\
            \textbf{[ms]}
          \end{tabular} \\
        \midrule

        \multirow{3}{*}{Obstacle-free}
        & DDIM     & Success   & \multirow{3}{*}{$M_{\mathrm{pl}}$} & 64.33 & 92.66 \\
        & BC-MLP   & Success   &                                    & 67.86 & 0     \\
        & DRK-Flow & Success   &                                    & 62.14 & 1.35  \\
        \midrule

        \multirow{3}{*}{\shortstack{Small-amplitude\\jitter}}
        & DDIM     & Success   & \multirow{3}{*}{$M_{\mathrm{pl}}$} & 68.60 & 97.09 \\
        & BC-MLP   & Success   &                                    & 73.72 & 0     \\
        & DRK-Flow & Success   &                                    & 66.36 & 1.52  \\
        \midrule

        \multirow{3}{*}{\shortstack{Large-amplitude\\jitter}}
        & DDIM     & Success   & \multirow{3}{*}{$M_{\mathrm{mc}}$} &    4.17   & 97.10 \\
        & BC-MLP   & Collision &                                    & --    & 0     \\
        & DRK-Flow & Success   &                                  &   5.25      & 1.56  \\
        \midrule

        \multirow{3}{*}{Axial insertion}
        & DDIM     & Success   & \multirow{3}{*}{$M_{\mathrm{dl}}$} &    45.85   & 100.21 \\
        & BC-MLP   & Unreached &                                    & --    & 0     \\
        & DRK-Flow & Success   &                                    &    42.55   & 1.43  \\
        \midrule

        \multirow{3}{*}{Pitching motion}
        & DDIM     & Success   & \multirow{3}{*}{$M_{\mathrm{ld}}$} &    2.84   & 98.46 \\
        & BC-MLP   & Collision &                                    & --    & 0     \\
        & DRK-Flow & Success   &                                    &    1.41   & 1.45  \\
        \midrule

        \multirow{3}{*}{\shortstack{Repeated\\intrusions}}
        & DDIM     & Unreached & \multirow{3}{*}{$M_{\mathrm{mc}}$} & --    & 94.11 \\
        & BC-MLP   & Collision &                                    & --    & 0     \\
        & DRK-Flow & Success   &                                    & 2.89 & 1.69  \\
        \bottomrule
    \end{tabular*}
\end{table}

\begin{figure*} [t] %若为figure*则占用双栏，不用则占用单栏。后面的[]是控制参数[h-当前位置，t-顶端，b-底部，p-浮动状态]
	\centering
	\includegraphics[scale=0.5]{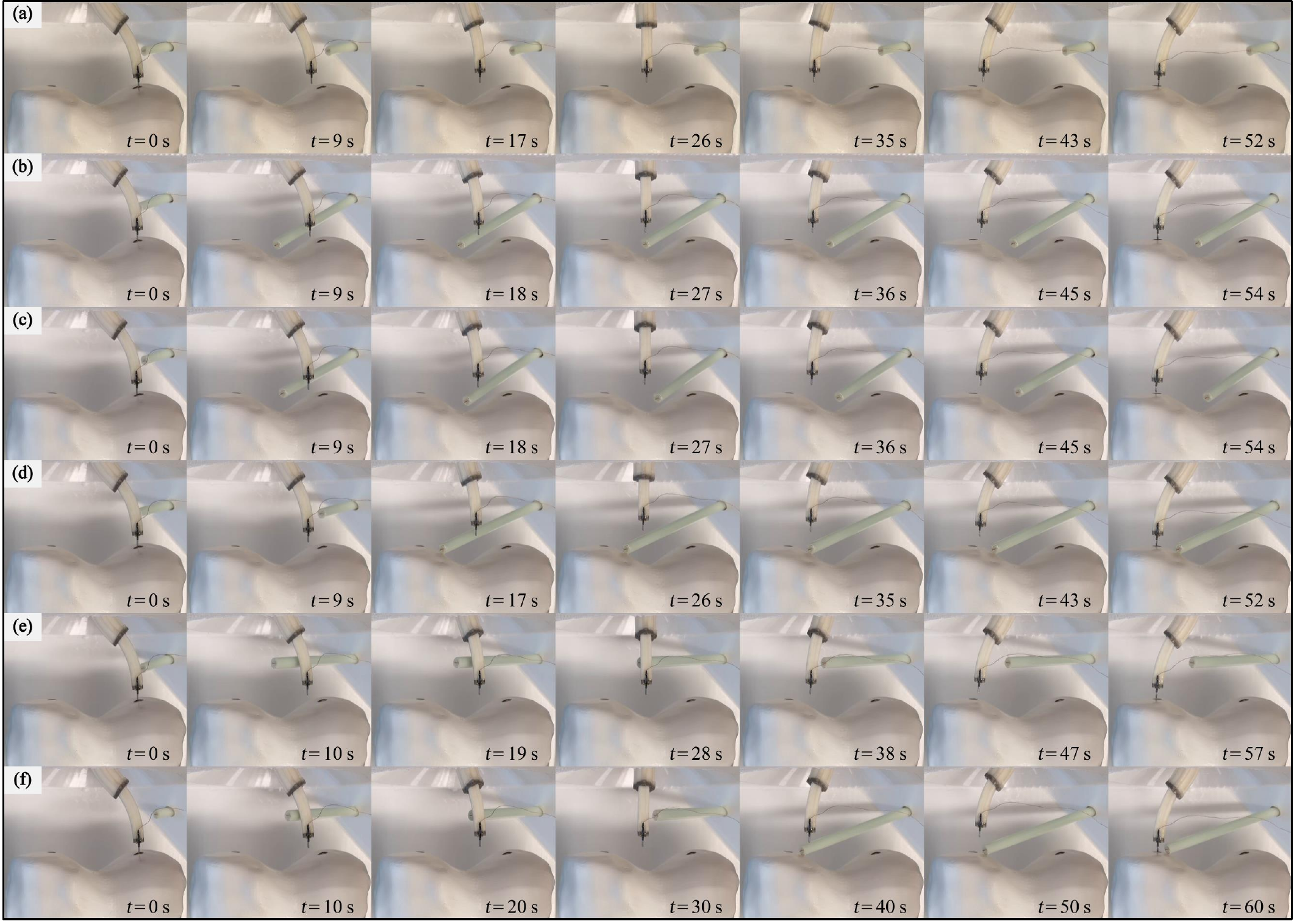} %插入图像，大括号中表示的是：指定文件名。[]中表示图的缩放系数。
	\centering %居中
	\caption{Experimental validation of DRK-Flow-based online motion planning in a knee phantom. (a) Obstacle-free. (b) Small-amplitude jitter. (c) Large-amplitude jitter. (d) Axial insertion. (e) Pitching motion. (f) Repeated intrusions.}
	\label{Fig_exp} 
\end{figure*}

\begin{figure} [t] %若为figure*则占用双栏，不用则占用单栏。后面的[]是控制参数[h-当前位置，t-顶端，b-底部，p-浮动状态]
	\centering
	\includegraphics[scale=0.5]{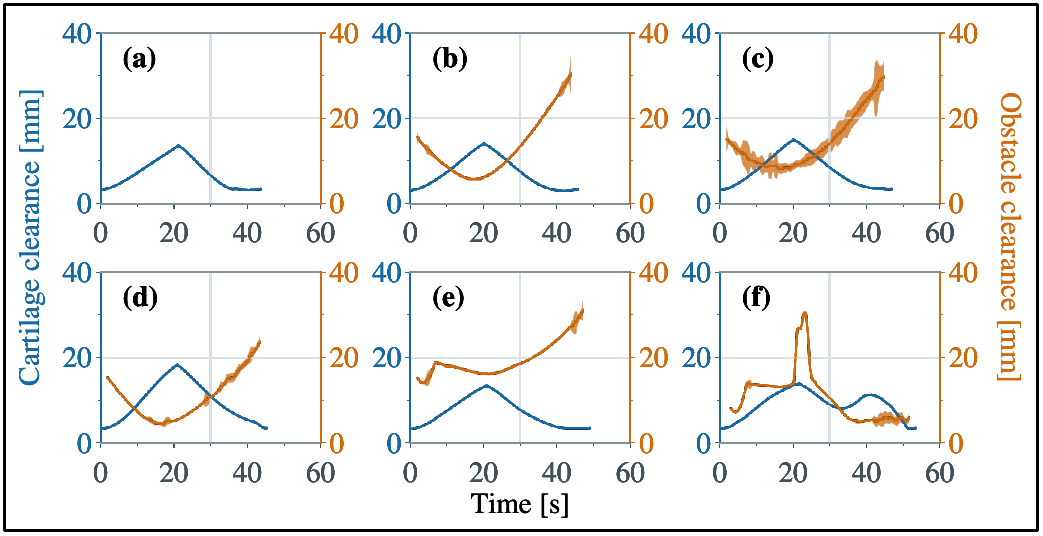} %插入图像，大括号中表示的是：指定文件名。[]中表示图的缩放系数。
	\centering %居中
	\caption{Minimum clearances from the reconstructed BCR body to the cartilage surface (blue) and to the arthroscope (orange) during defect-to-defect transfers in representative physical trials. (a) Obstacle-free motion. (b) Small-amplitude jitter. (c) Large-amplitude jitter. (d) Axial insertion. (e) Pitching motion. (f) Repeated intrusions.}
	\label{Fig_clearance} 
\end{figure}

\subsection{Online Motion Planning in Physical Experiments}
The target command update rate was set to 20 Hz. Six scenarios were considered in the physical experiments. In the obstacle-free scenario, the BCR moved from the initial defect to the target defect without interference from the arthroscope. In the other five scenarios, an operator manually moved the arthroscope during transfer to simulate small-amplitude jitter, large-amplitude jitter, axial insertion, pitching motion, or repeated intrusions. In the repeated-intrusion scenario, the operator moved the arthroscope into the BCR’s planned path at several stages of a single transfer to assess the planner’s response to successive disturbances. At each planning update, DRK-Flow used the latest electromagnetic tracking measurements to determine the poses of both the arthroscope and the target defect relative to the BCR tip and to generate the next actuation command. The BCR body configuration was reconstructed using a Kalman filter \cite{Anderson2017ShapeSensing} that fused DRK model predictions with electromagnetically tracked tip poses.

Since the mean per-step planning times of MPC and DDPM in simulation far exceeded the time budget for a 20~Hz control loop [see Table~\ref{tab:planner_comparison}], BC-MLP and DDIM were selected as baselines for comparison with DRK-Flow. To evaluate the avoidance preferences under different obstacle motions, scenario-specific metrics and maximum latency were quantitatively compared across all six scenarios [see Table~\ref{tab:physical_comparison}]. The path length was calculated by summing the Euclidean distances between consecutive BCR-tip positions recorded by the electromagnetic tracking system and was reported only for successful transfers. The BCR body configuration was reconstructed using a Kalman filter \cite{Anderson2017ShapeSensing} that fused DRK model predictions with electromagnetically tracked tip poses. The minimum clearances from the entire BCR to the cartilage surface and to the arthroscope were then computed using \eqref{eq:capsule_clearances}. The maximum latency was defined as the maximum amount by which the per-step planning time exceeded the control period.

DRK-Flow successfully completed the defect-to-defect transfer in all six scenarios. In the obstacle-free and small-amplitude jitter scenarios, DRK-Flow achieved shorter tip paths than both baselines. Compared with DDIM, DRK-Flow maintained greater minimum clearance under large-amplitude jitter, exhibited a shorter mean deployed length during axial insertion, and better preserved segment lengths during pitching. Under repeated intrusions, DRK-Flow was the only planner to successfully complete the transfer. Compared with DDIM, DRK-Flow reduced the mean maximum latency across the six scenarios by 98.45\%, with the maximum overrun limited to 3.38\% of the control period at 20 Hz. Although BC-MLP exhibited no latency beyond the control period, it achieved the lowest task success rate. These results demonstrate the adaptability of DRK-Flow to different obstacle motions while maintaining real-time planning performance.

\begin{table}[t]
    \centering
    \caption{Comparison of online planners.}
    \label{tab:online_planner_comparison}
    \footnotesize
    \renewcommand{\arraystretch}{1.15}
    \setlength{\tabcolsep}{1.5pt}

    \begin{tabular*}{\columnwidth}{@{\extracolsep{\fill}}ccccccc@{}}
        \toprule
        \textbf{Ref.}
        & \textbf{Model}
        & \textbf{Planner}
        & \makecell[c]{\textbf{Ctrl. freq.}\\\textbf{[Hz]}}
        & \makecell[c]{\textbf{Multim.}\\\textbf{actions}}
        & \makecell[c]{\textbf{Horizon}\\\textbf{steps}}
        & \makecell[c]{\textbf{Dyn.}\\\textbf{avoid.}} \\
        \midrule
        \cite{176} & PCC          & NMPC         & 30   & No  & 2  & No  \\
        \cite{206} & PCC          & NMPC-CCA     & 10   & No  & 4  & No  \\
        \cite{204} & CC           & FSM-STO-IMPC & 10   & No  & 5  & Yes \\
        \cite{205} & CC           & APF-IMPC     & 2.50 & No  & 6  & No  \\
        Ours       & Cosserat rod & DRK-Flow     & 20   & Yes & 20 & Yes \\
        \bottomrule
    \end{tabular*}
\end{table}

To further evaluate the repeatability of DRK-Flow, five additional trials were conducted in each scenario. Representative experimental results are shown in Fig. \ref{Fig_exp}\textcolor{darkred}{(a)--(f)} and the Supplementary Video. In the obstacle-free scenario, the BCR reached the target defect along a nearly straight path. Across all five dynamic scenarios, the BCR adjusted its trajectory online in response to arthroscope motion and reached the target defect without collision in every trial [see Fig.~\ref{Fig_clearance}]. Overall, these results demonstrate the feasibility of DRK-Flow for online obstacle avoidance during defect-to-defect transfer.

\subsection{Comparison with Existing Online Planners}

Few studies have addressed online motion planning for defect-to-defect transitions in intracavitary bioprinting. Table~\ref{tab:online_planner_comparison} therefore compares DRK-Flow with representative online planners for CRs. Nonlinear model predictive control with continuous collision avoidance and input mapping (NMPC-CCA)~\cite{206} and artificial potential field-based improved model predictive control (APF-IMPC)~\cite{205} achieved trajectory tracking while avoiding static obstacles. Nonlinear model predictive control (NMPC)~\cite{176} used few prediction steps to track targets at a high control rate in confined spaces. A hierarchical planner combining a finite state machine, a super-twist observer, and two-layer improved model predictive control (FSM-STO-IMPC)~\cite{204} addressed dynamic obstacle avoidance. These methods rely on a CC/PCC model and achieve their reported control rates while optimizing a single trajectory per update with relatively few steps per prediction horizon. In comparison, DRK-Flow uses the mechanics-based Cosserat rod model to assess the feasibility of each trajectory over more prediction steps while maintaining a high update rate. It also generates multimodal candidate action trajectories that reflect distinct avoidance preferences, allowing the planner to adjust its avoidance preference online in response to the observed arthroscope motion.

\section{CONCLUSION}
\label{section_7}
During minimally invasive knee cartilage repair, unpredictable motion of the arthroscope or other instruments within the joint cavity can compromise the safety and continuity of the BCR’s defect-to-defect transitions.

In this paper, DRK-Flow was developed as a physics-guided online multimodal motion planner for rod-driven BCRs. For geometric reduction, DRK used inter-rod constraints to obtain equivalent Cosserat rods with fewer independent strain fields. For computational reduction, strain-field parameterization and AD-REP enabled real-time equilibrium updates without per-step iterative solves while suppressing numerical drift. When the nominal trajectory was obstructed, MEDG performed weight-diversified optimization from identical BCR and obstacle states using DRK-based equilibrium predictions, yielding physically feasible expert actions with distinct avoidance preferences. Trained on these actions with DRK-based kinetostatic regularization, MP-CRF generated multimodal candidates online without repeated nonlinear optimization. Gaussian latent-space partitioning enabled coverage of distinct avoidance modes with few candidates. A state-dependent safety layer used DRK predictions to assess whole-body feasibility and select the lowest-cost feasible action. Simulations and physical experiments demonstrated that DRK-Flow generalized to dynamic scenarios despite the arthroscope remaining stationary during expert avoidance maneuvers. DRK-Flow adapted the BCR’s trajectory online in response to arthroscope motion, enabling collision-free defect-to-defect transitions.

In the future, experiments will be conducted on cadaveric knee specimens to further assess the robustness of DRK-Flow under potentially more restrictive anatomical constraints.

\bibliographystyle{IEEEtran}
\bibliography{references}

\vspace{-30pt}

\vfill

\end{document}